\documentclass[pdflatex,sn-mathphys-ay, iicol]{sn-jnl}

\usepackage{graphicx}%
\usepackage{multirow}%
\usepackage{amsmath,amssymb,amsfonts}%
\usepackage{amsthm}%
\usepackage{mathrsfs}%
\usepackage[title]{appendix}%
\usepackage{textcomp}%
\usepackage{manyfoot}%
\usepackage{booktabs}%
\usepackage{algorithm}%
\usepackage{algorithmicx}%
\usepackage{algpseudocode}%
\usepackage{listings}%

\usepackage[table]{xcolor}
\usepackage{pifont}
\definecolor{codebg}{HTML}{F5F5ED}          
\definecolor{codegreen}{RGB}{46,139,87}     
\definecolor{codekw}{RGB}{199,21,133}       
\usepackage{tcolorbox}
\usepackage[leftcaption]{sidecap}

\theoremstyle{thmstyleone}%
\theoremstyle{thmstyletwo}%

\theoremstyle{thmstylethree}%

\newcommand{\resup}[1]{\textcolor{black}{$\uparrow\!#1$}}
\newcommand{\resd}[1]{\textcolor{black}{$\downarrow\!#1$}}

\newcommand{\sigmoid}{\sigma}

\begin{document}

\title[DualCon-VG]{DualCon-VG: Test-Time Reinforcement Learning for Visual Grounding via Dual Consistency}


\author[1,4]{\fnm{Jinyang} \sur{Du}}\email{dujinyang@buaa.edu.cn}

\author[3]{\fnm{Guoqing} \sur{Li}}\email{liguoqing04@buaa.edu.cn}

\author*[4]{\fnm{Hongkun} \sur{Dou}}\email{douhongkun@bza.edu.cn}
\author*[1]{\fnm{Hongjue} \sur{Li}}\email{lihongjue@buaa.edu.cn}
\author*[1,2,4]{\fnm{Yue} \sur{Deng}}\email{ydeng@buaa.edu.cn}

\affil[1]{\orgdiv{School of Astronautics}, \orgname{Beihang University}, \orgaddress{\city{Beijing}, \postcode{100191}, \country{China}}}

\affil[2]{\orgdiv{School of Artificial Intelligence}, \orgname{Beihang University}, \orgaddress{\city{Beijing}, \postcode{100191}, \country{China}}}

\affil[3]{\orgdiv{National College for Excellent Engineers}, \orgname{Beihang University}, \orgaddress{\city{Beijing}, \postcode{100191}, \country{China}}}

\affil[4]{\orgname{Zhongguancun Academy}, \orgaddress{\city{Beijing}, \postcode{100094}, \country{China}}}


\abstract{Visual grounding requires models to localize image regions according to language instructions and is a fundamental capability of vision-language models (VLMs). While supervised fine-tuning and reinforcement learning have advanced this capability, they still rely on additional annotations to adapt VLMs to new scenarios. Test-time reinforcement learning (TTRL) offers a label-free alternative, yet extending it to visual grounding remains challenging because continuous coordinate outputs are incompatible with standard consensus-based methods, and spatial agreement alone does not guarantee semantic alignment with the instruction. To address these challenges, we propose DualCon-VG, a TTRL framework that leverages the reciprocal tasks of visual grounding and visual referring to evaluate dual consistency for reliable pseudo-label selection. From the visual grounding perspective, we introduce a Spatial Consistency Score measuring each candidate's agreement with spatial consensus. From the visual referring perspective, we design a Semantic Consistency Score measuring how strongly each candidate region supports the instruction via visual information gain. DualCon-VG combines the two scores to select a pseudo-label from the sampled candidates, which then provides localization rewards for policy optimization. Experiments on general visual grounding (GVG) and Graphical User Interface (GUI) grounding benchmarks show that DualCon-VG delivers consistent improvements across both domains. In particular, it achieves steady gains on GVG using only 256 unlabeled samples, including a 4.0\% accuracy improvement on GroundingSuite. On GUI grounding, it surpasses the base model by 6.68\% on ScreenSpot-v2. These results demonstrate the potential of TTRL for visual grounding, establishing DualCon-VG as a data-efficient, label-free adaptation framework.}

\keywords{Visual grounding, Test-time reinforcement learning, Pseudo-labeling, Vision-language models}



\maketitle

\section{Introduction}\label{sec:introduction}

\begin{figure*}[!t]
    \centering
    \includegraphics[width=\textwidth]{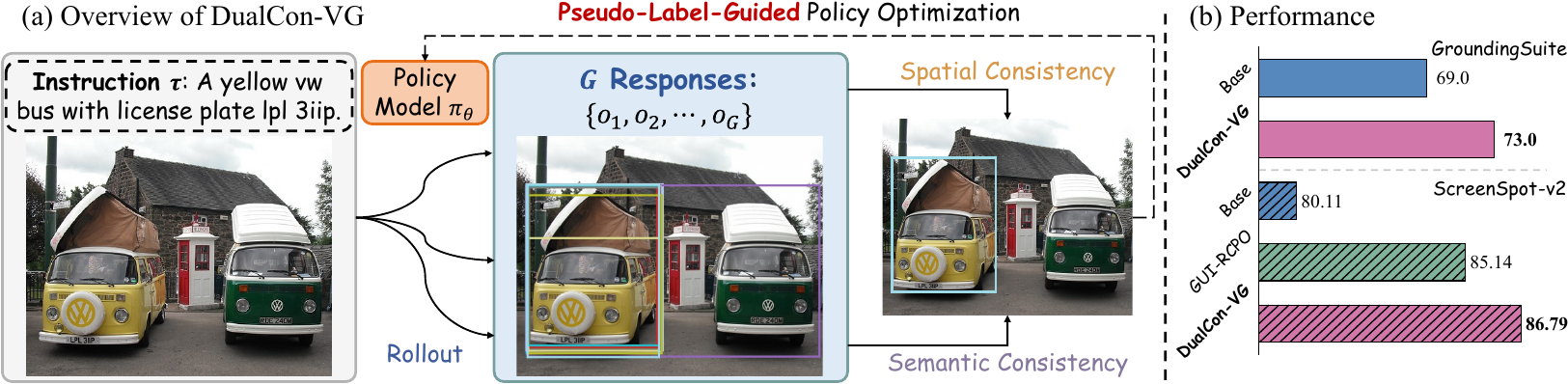}
    \caption{\textbf{(a) Overview of DualCon-VG.} On unlabeled test data, DualCon-VG evaluates sampled candidates via dual consistency, combining spatial consistency from visual grounding with semantic consistency from visual referring, to select reliable pseudo-labels for policy optimization. \textbf{(b) Performance.} Average accuracy evaluated separately on GroundingSuite and ScreenSpot-v2, using Qwen2.5-VL-3B-Instruct as the base model.}
    \label{fig:introduction}
\end{figure*}

Visual grounding~\citep{peng2023kosmos,you2024ferret} aims to localize the image region referred to by a given natural language instruction and is fundamental to fine-grained vision-language \mbox{understanding}. By explicitly linking linguistic expressions to visual elements~\citep{Li_2026_GroundingME}, it supports a wide range of complex \mbox{downstream} applications, including robotic manipulation~\citep{huang2025roboground,li2025vip,zheng2026pasg}, autonomous driving~\citep{Zhang2026OmniDriveR1,Liao2026ThinkDeeper}, and multimodal reasoning~\citep{cao2025ground,wang2026vgr,Wu2026GroundedCoT, luo2026dr}, where precise localization is critical for reliable perception and decision-making.

Recent progress in visual grounding has been driven primarily by two training paradigms, namely supervised fine-tuning (SFT) on large-scale annotated datasets~\citep{chen2022understanding, zhao2023bubogpt,luo2024towards, liu2024grounding,lai2024lisa, sun2025visual, zhu2026ioupd} and reinforcement learning (RL) with task-specific localization rewards~\citep{shen2025vlm, liu2025visual, bai2025univg, huang2025samr}. Despite their effectiveness, both paradigms face two fundamental limitations. First, they primarily optimize models during training, leaving the potential for test-time adaptation largely untapped. Second, they rely heavily on precise spatial annotations, which hinders scaling to new domains and complex scenarios where labeled data are scarce or unavailable~\citep{zuo2025ttrl}. Although unsupervised and weakly supervised visual grounding methods have been explored to reduce this reliance on annotations~\citep{wang2024omniq, he2024improved}, they remain restricted to training-time optimization and depend on external detectors. These limitations motivate exploring how models can adapt and improve their visual grounding capabilities at test time without explicit supervision or ground-truth rewards.

Test-time reinforcement learning (TTRL)~\citep{zuo2025ttrl,he2026far,yu2026restrain} has recently emerged as a promising paradigm for adapting models directly on unlabeled test data using self-generated rewards. This paradigm has also been extended to vision-language models (VLMs), with \citet{singh2026ttrv} introducing TTRV to derive test-time rewards from prediction frequency and output diversity. These advances naturally motivate applying TTRL to visual grounding, yet the task's continuous output space introduces distinct challenges. Unlike reasoning tasks with discrete answers, visual grounding predicts spatial coordinates, making it difficult to directly apply methods that derive pseudo-labels or rewards from answer frequency. Although GUI-RCPO~\citep{du2026test} has explored TTRL for Graphical User Interface (GUI) grounding, a specialized form of visual grounding, its reward design is tailored to this setting and does not readily generalize to broader visual grounding scenarios. More critically, it relies solely on region consistency among sampled predictions, which can introduce noisy supervision signals. Spatial agreement alone does not guarantee semantic alignment with the text instruction, and such consensus-based supervision can therefore reinforce systematically incorrect predictions~\citep{he2026far,lin2026detecting}.

To obtain reliable and generalizable supervision beyond spatial agreement alone, we turn to visual referring, the inverse task of visual grounding that maps an image region back to language, to verify semantic alignment. Specifically, if a candidate region genuinely contains the referred target, preserving its visual content should make the original instruction easier for the model to predict. Motivated by this observation, we propose \textbf{DualCon-VG}, a TTRL framework for \textbf{V}isual \textbf{G}rounding via \textbf{Dual} \textbf{Con}sistency that leverages the reciprocal tasks of visual grounding and visual referring. As illustrated in Fig.~\ref{fig:introduction}(a), DualCon-VG evaluates each sampled candidate using two complementary signals, namely a \textbf{Spatial Consistency Score} that measures the agreement of each candidate region with the spatial consensus across multiple visual grounding predictions and a \textbf{Semantic Consistency Score} from the visual referring perspective that quantifies region-instruction alignment via visual information gain~\citep{shannon1948mathematical}. The latter mitigates pseudo-label noise caused by relying solely on spatial agreement. By jointly leveraging both scores, DualCon-VG selects reliable pseudo-labels and constructs self-supervised rewards for Group Relative Policy Optimization (GRPO)~\citep{shao2024deepseekmath}, enabling effective test-time adaptation across diverse visual grounding scenarios without additional annotations.

To validate the effectiveness of our proposed DualCon-VG, we evaluate it on RefCOCOs and GroundingSuite~\citep{hu2025groundingsuite} for general visual grounding (GVG) and the ScreenSpot series benchmarks for GUI grounding. Using only 256 unlabeled test samples, DualCon-VG delivers consistent gains on RefCOCOs, even matching larger models fine-tuned with labeled data, while improving over the baseline by 4.0\% on GroundingSuite. On ScreenSpot-v2~\citep{wu2025osatlas}, DualCon-VG achieves a remarkable 6.68\% average accuracy improvement over the baseline and outperforms GUI-RCPO~\citep{du2026test}. Overall, these results confirm the strong generalization and data efficiency of DualCon-VG across diverse grounding scenarios without labeled supervision.

The main contributions of this work are summarized as follows: 

\begin{itemize}
\item We propose \textbf{DualCon-VG}, a test-time reinforcement learning framework that leverages the reciprocity between visual grounding and visual referring to assess sampled candidate regions via dual consistency, enabling label-free adaptation.
\item We introduce two complementary scores to instantiate dual consistency for reliable pseudo-label selection. The \textbf{Spatial Consistency Score} captures consensus among continuous coordinate predictions, while the \textbf{Semantic Consistency Score} adopts a visual referring formulation to assess region-instruction alignment via visual information gain, mitigating the limitations of spatial consensus alone.
\item Extensive experiments on GVG and GUI grounding benchmarks demonstrate the effectiveness and data efficiency of DualCon-VG. On GVG, it achieves consistent gains using only 256 unlabeled test samples, including a 4.0\% accuracy improvement on GroundingSuite, while on GUI grounding it surpasses the base model by 6.68\% on ScreenSpot-v2. Furthermore, ablation studies confirm the complementarity of the two consistency scores.
\end{itemize}

\section{Related Work}\label{sec:related-work}
\subsection{Visual Grounding}
Visual grounding aims to localize a target region in an image conditioned on a textual instruction. As a fundamental capability of vision-language models, it underpins a broad range of downstream applications~\citep{huang2025roboground, Zhang2026OmniDriveR1, wang2026vgr, tang2026gui}. Early approaches~\citep{subramanian2022reclip,li2022grounded, jin2023refclip, cheng2024yolo} build on pretrained vision-language models such as CLIP~\citep{radford2021learning} to align candidate regions with textual queries. With the rapid development of multimodal large language models (MLLMs), recent studies leverage their enhanced cross-modal understanding to handle more complex grounding instructions, typically through supervised fine-tuning (SFT)~\citep{zhao2023bubogpt, zhang2024llava, li2024groundinggpt,lai2024lisa, li2025migician, sun2025visual, zhu2026ioupd}. However, SFT-based methods remain heavily dependent on large-scale annotated data and often exhibit limited generalization to out-of-distribution data. To alleviate this limitation, a growing body of work adopts reinforcement learning (RL) for visual grounding, achieving substantial gains with limited training data while preserving generalization~\citep{liu2025visual, bai2025univg,liu2026visionreasoner, cao2025ground, wang2025pixelthink, huang2025samr, yu2025perceptionr}. For instance, VLM-R1~\citep{shen2025vlm} applies RL with verifiable localization rewards to box-level grounding, and Seg-Zero~\citep{liu2025seg} extends this paradigm to pixel-level grounding. Despite these advances, both SFT- and RL-based approaches remain reliant on labeled data for supervision or reward signals, limiting their adaptation to new domains where annotations are scarce or costly to acquire.

\subsection{Pseudo-Labeling for Visual Grounding}
To reduce the high cost of precise spatial annotations, semi-supervised object detection methods~\citep{xu2021softteacher, liu2021unbiased, li2022pseudoco, wang2023consistentteacher} train a teacher model on labeled data to generate pseudo-boxes on unlabeled images for supervising a student model. RefTeacher~\citep{sun2023refteacher} adapts this teacher-student paradigm to visual grounding. Recent visual grounding studies have further explored unsupervised~\citep{jiang2022pseudoq, wang2024omniq} and weakly supervised~\citep{yeh2018unsupervised, liu2023confidenceaware, he2024improved, xu2026structured} paradigms. Using only unlabeled images, unsupervised methods such as Pseudo-Q~\citep{jiang2022pseudoq} extract candidate boxes via a pretrained detector and synthesize region-query pairs through pseudo-query generation. Weakly supervised methods instead train on box-free image-query pairs by matching queries against detector-extracted proposals to form pseudo-labels. For example, SVCR~\citep{xu2026structured} models pairwise anchor relations to align proposals with compositional and relational instructions. Despite reducing reliance on box annotations via synthetic pairing or weakly supervised alignment, these methods still operate at training time, typically depending on external detectors for offline proposal extraction or pair construction to train conventional specialist models. In contrast, DualCon-VG adapts pretrained VLMs directly on unlabeled test data via reinforcement learning. Rather than explicitly generating pseudo-queries, it exploits the reciprocity between visual grounding and visual referring to derive dual-consistency signals for pseudo-label selection.

\subsection{Test-Time Reinforcement Learning}
Moving beyond such training-time paradigms, test-time adaptation (TTA) offers an orthogonal direction by updating pretrained models on new target domains without access to source data or target labels~\citep{wang2020tent,fan2025robust,huang2026prototypebased}. Recent studies have further extended TTA to object detection~\citep{liu2024mlfa, chen2025mos} and visual grounding~\citep{yang2026grounding}. Along this line, test-time reinforcement learning (TTRL) integrates TTA with reinforcement learning, enabling policy optimization directly on unlabeled test data using self-generated reward signals~\citep{zuo2025ttrl, he2026far, yu2026restrain, lin2026detecting, singh2026ttrv, liu2026fly, wang2026ttpo, liu2026learning}. For instance, \citet{zuo2025ttrl} formulate the TTRL setting by constructing pseudo-labels through majority voting and demonstrate its effectiveness on unlabeled test data. \citet{singh2026ttrv} extend this paradigm to VLMs by combining frequency-based rewards with entropy-based diversity control. Subsequent studies by~\citet{he2026far} and~\citet{lin2026detecting} identify a key limitation of consensus-based supervision, showing that model agreement does not necessarily imply correctness and can instead reinforce erroneous predictions. To mitigate the resulting pseudo-label noise, \citet{liu2026learning} treat trajectories inconsistent with the pseudo-label as relatively reliable negative samples and propose applying GRPO only to these negative trajectories. In parallel, \citet{wang2026ttpo} introduce TTPO, which asymmetrically optimizes sampled trajectories by distilling those consistent with the pseudo-label via On-Policy Self-Distillation~\citep{zhao2026self}, while penalizing inconsistent ones with GRPO. This design reduces the risk of an erroneous pseudo-label uniformly steering all trajectories toward the same incorrect prediction. Among existing TTRL methods, GUI-RCPO~\citep{du2026test} is most closely related to our work. It extends TTRL to GUI grounding by deriving self-supervised rewards from region consistency across sampled predictions. However, GUI-RCPO is specifically designed for GUI grounding, and its region-consistency reward can bias optimization toward overly compact predictions. More importantly, relying solely on spatial consensus makes it difficult to distinguish spatially consistent yet semantically misaligned predictions from those that truly match the instruction. To address these limitations, we propose DualCon-VG, a TTRL framework for broader visual grounding tasks that evaluates each candidate via dual consistency, combining spatial consistency across sampled grounding predictions with semantic consistency from the visual referring perspective for more reliable pseudo-label selection.

\section{Method}\label{sec:method}

\subsection{Preliminaries}\label{sec:preliminary}
\subsubsection{Group Relative Policy Optimization (GRPO)}\label{sec:grpo}

Group Relative Policy Optimization (GRPO), first introduced in DeepSeekMath~\citep{shao2024deepseekmath}, is a value-free variant of Proximal Policy Optimization (PPO) that computes relative advantages by normalizing rewards within each response group. Specifically, in vision-language tasks, given an image-query pair $(I,q)$, GRPO samples a group of $G$ candidate responses from the old policy model $\pi_{\theta_{\mathrm{old}}}$:
\begin{equation}
    \label{eq:grpo-sampling}
    o_i \sim \pi_{\theta_{\mathrm{old}}}(\cdot \mid I,q),
    \qquad i=1,\ldots,G.
\end{equation}

Each complete response $o_i$ is assigned a scalar reward $r_i=R(a_i, a^*)$, where $a_i$ denotes the answer extracted from the response $o_i$ and $a^*$ denotes the ground-truth annotation. The group-relative advantage $A_i$ is then computed by normalizing these rewards within the sampled group:
\begin{equation}
    \label{eq:grpo-advantage}
    A_i = \frac{r_i-\mathrm{mean}\{r_1,r_2,\dots,r_G\}}{\mathrm{std}\{r_1,r_2,\dots,r_G\}}.
\end{equation} 

Based on these advantages, GRPO updates the policy $\pi_{\theta}$ with the following objective:
\begin{equation}
\label{eq:grpo}
\begin{aligned}
\mathcal{J}_{\mathrm{GRPO}}(\theta)
&= \mathbb{E}_{\{o_i\}_{i=1}^{G} \sim \pi_{\theta_{\mathrm{old}}}(\cdot \mid I, q)} \\
&\quad \Bigg[
\frac{1}{G} \sum_{i=1}^{G} \frac{1}{|o_i|} \sum_{t=1}^{|o_i|}
\Big\{
\min\!\Big(
\phi_{i,t}(\theta) A_i, \\
&\qquad \operatorname{clip}\!\big(\phi_{i,t}(\theta), 1-\varepsilon, 1+\varepsilon\big) A_i
\Big) \\
&\qquad - \beta \mathbb{D}_{\mathrm{KL}}\!\big[\pi_{\theta} \,\|\, \pi_{\mathrm{ref}}\big]
\Big\} \Bigg],
\end{aligned}
\end{equation}
where $\phi_{i,t}(\theta) = \frac{\pi_{\theta}(o_{i,t} \mid I, q, o_{i, <t})}{\pi_{\theta_{\mathrm{old}}}(o_{i,t} \mid I, q, o_{i, <t})}$, $\pi_{\mathrm{ref}}$ is the reference policy, $\theta$ denotes the parameters of the policy model, $\varepsilon$ is the clipping parameter limiting overly large policy updates, and $\beta$ is a hyperparameter controlling the KL penalty strength. This objective encourages the model to assign higher probability to responses with larger advantages within the group, while constraining policy updates through clipping and KL regularization.
\begin{figure*}[!t]
    \centering
        \includegraphics[width=\textwidth]{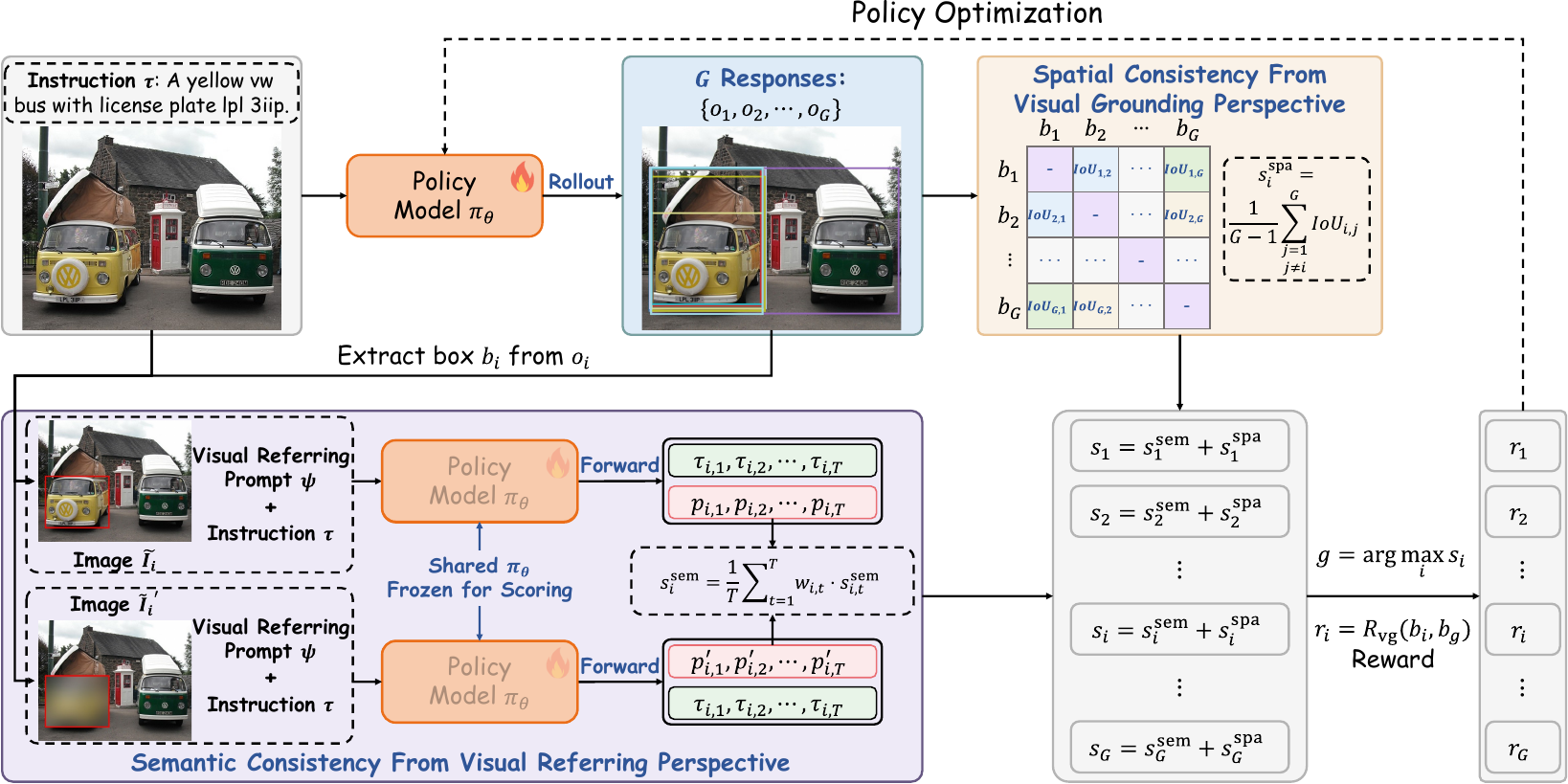}
        \caption{Overview of DualCon-VG. Given an input image $I$ and a grounding instruction $\tau$, the policy model first samples a group of candidate bounding boxes $\{b_i\}_{i=1}^{G}$. Each candidate $b_i$ is evaluated by a Spatial Consistency Score $s_i^{\mathrm{spa}}$ from the visual grounding perspective, measuring its agreement with the overall spatial consensus across the sampled boxes, and a Semantic Consistency Score $s_i^{\mathrm{sem}}$ from the visual referring perspective, assessing how strongly the enclosed visual content supports the instruction $\tau$ via token-level probability changes under visual perturbation. Finally, DualCon-VG selects the candidate with the highest combined score as the pseudo-label $\hat{b}$ to compute localization rewards for policy optimization.}
        \label{fig:dualcon-vg}
\end{figure*}

\subsubsection{Test-Time Reinforcement Learning for Visual Grounding}\label{sec:problem-formulation}

In GRPO-based visual grounding, the policy model aims to localize the image region specified by a textual instruction. Given an image $I$ and an instruction $\tau$, a predefined template converts $\tau$ into a task query $q$, forming the input $x=(I,q)$. Following Eq.~\ref{eq:grpo-sampling}, the policy model generates $G$ responses, from which a box parser $f_{\mathrm{box}}$ extracts the corresponding bounding boxes:
\begin{equation}
    \label{eq:grpo-box-parser}
    \mathcal{B}=\{b_i=f_{\mathrm{box}}(o_i)\}_{i=1}^{G}.
\end{equation}

In the standard supervised setting, each input is paired with a ground-truth bounding box $b_{\mathrm{gt}}$, and each response $o_i$ receives a task-specific localization reward $r_i^{\mathrm{gt}} = R_{\mathrm{vg}}(b_i, b_{\mathrm{gt}})$ measuring the localization quality of $b_i$ relative to $b_{\mathrm{gt}}$.

In TTRL, however, the policy model is adapted on unlabeled test data, where ground-truth bounding boxes are unavailable. A natural solution is to estimate a \textbf{pseudo-label} $\hat{b}$ from the image $I$, the instruction $\tau$, and the candidate bounding boxes $\mathcal{B}$, and use it as a surrogate localization target to compute the reward $r_i=R_{\mathrm{vg}}(b_i,\hat{b})$. \textbf{The central challenge of TTRL for visual grounding thus lies in obtaining a reliable pseudo-label $\hat{b}$ to guide policy optimization.}

\subsection{DualCon-VG}
\label{sec:dualcon-vg}
To address this challenge, we propose DualCon-VG, a dual-consistency TTRL framework that leverages the reciprocity between visual grounding and visual referring to select reliable pseudo-labels from sampled predictions. As shown in Fig.~\ref{fig:dualcon-vg}, DualCon-VG evaluates each candidate bounding box through a Spatial Consistency Score from the visual grounding perspective (Section~\ref{sec:spatial}) and a Semantic Consistency Score from the visual referring perspective (Section~\ref{sec:semantic}). To support the computation of the Semantic Consistency Score, we further introduce a visual perturbation strategy (Section~\ref{sec:visual-perturbation}) along with task-specific referring prompts tailored to general visual grounding and GUI grounding (Section~\ref{sec:prompt}). Finally, DualCon-VG combines the two scores to select a pseudo-label for computing localization rewards and updating the policy with GRPO (Section~\ref{sec:pseudo-label-construction}).

\begin{figure*}[!t]
\centering
    \includegraphics[width=\textwidth]{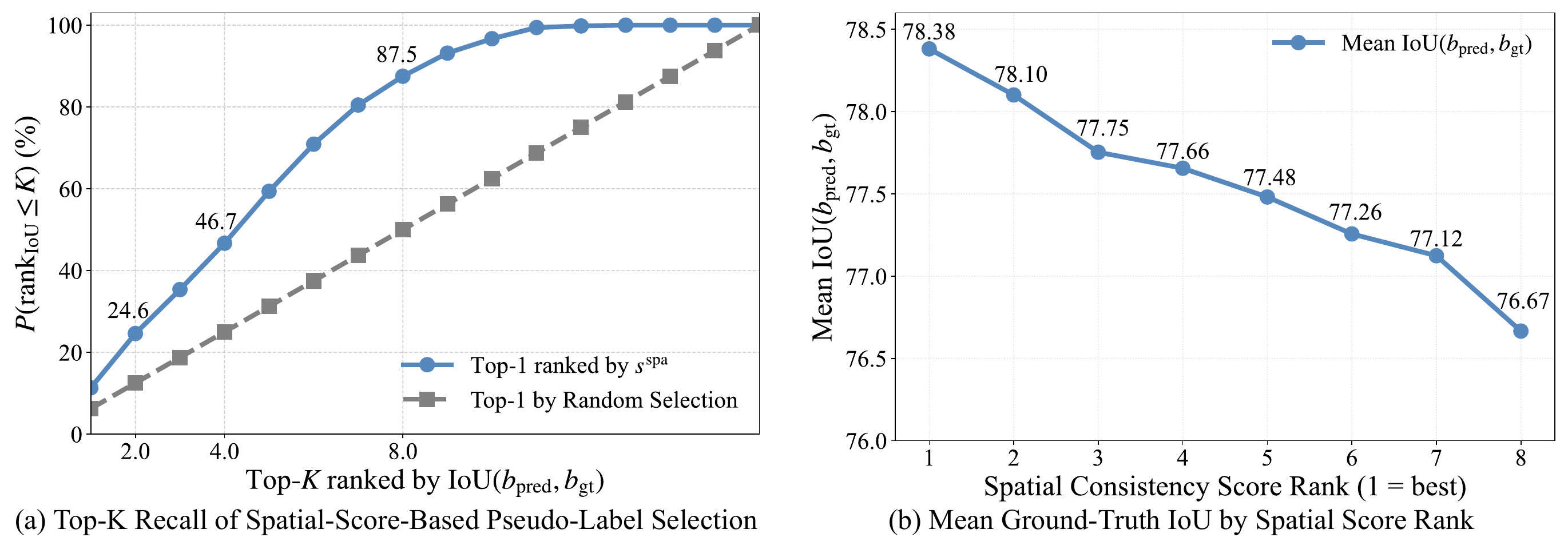}
    \caption{Relationship between the Spatial Consistency Score and localization quality. \textbf{(a)} Cumulative probability that the candidate selected by $s_i^{\mathrm{spa}}$ is among the top-$K$ predictions ranked by IoU with the ground-truth box, compared with random selection. \textbf{(b)} Mean ground-truth IoU of predictions at each spatial-consistency rank. Higher spatial consistency is consistently associated with better localization quality.}
    \label{fig:spatial-score-analysis}
\end{figure*}

\subsubsection{Spatial Consistency from the Visual Grounding Perspective}
\label{sec:spatial}
From the visual grounding perspective, reliable localizations for a given language instruction tend to exhibit strong spatial agreement across multiple stochastic rollouts. Inspired by consensus-based TTRL methods that infer pseudo-labels from agreement among the model's own outputs, we extend this principle to continuous coordinate predictions by measuring how closely each candidate bounding box aligns with the overall spatial consensus. Specifically, for each input, we sample $G$ responses from the policy model and extract the corresponding bounding boxes $\mathcal{B}=\{b_i\}_{i=1}^{G}$. We then define the \textbf{Spatial Consistency Score} of the $i$-th candidate as its mean Intersection over Union (IoU) with all other sampled boxes:
\begin{equation}
    \label{eq:spatial-score}
    s_i^{\mathrm{spa}} = \frac{1}{G-1}\sum_{j = 1,\, j\ne i}^{G}\operatorname{IoU}(b_i, b_j).
\end{equation}
By replacing exact-match counting with pairwise IoU, $s_i^{\mathrm{spa}}$ acts as a soft counterpart to majority voting that rewards candidates concentrated near the spatial consensus while penalizing spatially isolated outliers.

We further \textbf{examine whether the Spatial Consistency Score reflects localization quality}, measured by the ground-truth IoU $\operatorname{IoU}(b_i,b_{\mathrm{gt}})$. First, we measure the cumulative probability that the candidate selected by $s_i^{\mathrm{spa}}$ falls within the top-$K$ rollouts ranked by ground-truth IoU and compare it with that obtained by random selection. As shown in Fig.~\ref{fig:spatial-score-analysis}(a), selection by $s_i^{\mathrm{spa}}$ achieves substantially higher top-$K$ inclusion probabilities, indicating that it favors better-localized candidates. Second, we rank the sampled candidates by $s_i^{\mathrm{spa}}$ and compute the mean ground-truth IoU across the top eight ranks. Fig.~\ref{fig:spatial-score-analysis}(b) shows that higher-ranked candidates consistently attain greater mean IoU. Together, these observations confirm that stronger spatial agreement across grounding rollouts is associated with higher localization quality, supporting $s_i^{\mathrm{spa}}$ as a useful signal from the visual grounding perspective for pseudo-label selection.

\subsubsection{Semantic Consistency from the Visual Referring Perspective}
\label{sec:semantic}

Although $s_i^{\mathrm{spa}}$ provides a useful signal from the visual grounding perspective, Fig.~\ref{fig:spatial-score-analysis} shows that pseudo-labels selected by spatial consensus alone can still be inaccurate. As model agreement does not guarantee correctness~\citep{he2026far,lin2026detecting}, multiple rollouts may cluster tightly around a region that is semantically inconsistent with the instruction, causing consensus-based selection to reinforce erroneous localizations. Motivated by the generation-verification asymmetry~\citep{he2026far}, where verifying a given candidate is often more reliable than generating the correct prediction from scratch, we exploit the reciprocity between visual grounding and visual referring to verify candidate regions beyond spatial agreement. Specifically, while visual grounding acts as the generation process that localizes candidate regions from a language instruction, its inverse task, visual referring, maps a given region back to language and naturally serves as a verification mechanism. Building on this visual referring perspective, we design the \textbf{Semantic Consistency Score} to evaluate how strongly the visual content within each candidate region supports the original grounding instruction, thereby complementing the spatial consensus signal.

To compute this score for a candidate bounding box $b_i$, we construct a visual referring prompt $\psi$ (detailed in Section~\ref{sec:prompt}) that instructs the policy model to infer the grounding instruction corresponding to the enclosed region. Inspired by \citet{wang2026perception}, we assess how much the visual evidence within $b_i$ contributes to the likelihood of the original grounding instruction $\tau$ by contrasting two visual inputs. We first mark $b_i$ on the original image $I$ to obtain the unperturbed input $\tilde{I}_i$ and then corrupt the visual content inside $b_i$ while leaving the rest of the image unchanged to form its perturbed counterpart $\tilde{I}_i^{\prime}$ (detailed in Section~\ref{sec:visual-perturbation}). Both inputs are paired with the same prompt $\psi$, with the original instruction serving as the shared teacher-forced target sequence $\tau_i = \tau = \{\tau_{i,t}\}_{t=1}^{T}$, where $T = |\tau_i|$. With the prompt and target sequence held fixed, forward passes through the policy model yield two target-token probability sequences, $p_i = \{p_{i,t}\}_{t=1}^{T}$ and $p_i^{\prime} = \{p_{i,t}^{\prime}\}_{t=1}^{T}$, corresponding to $\tilde{I}_i$ and $\tilde{I}_i^{\prime}$, respectively:
\begin{align}
    p_{i,t}&=\pi_{\theta}(\tau_{i,t}\mid \tilde{I}_i, \psi, \tau_{i,<t}),\label{eq:p-original}\\
    p_{i,t}^{\prime}&=\pi_{\theta}(\tau_{i,t}\mid \tilde{I}_i^{\prime}, \psi, \tau_{i,<t}). \label{eq:p-perturbed}
\end{align}

From an information-gain perspective~\citep{shannon1948mathematical}, we quantify the visual contribution of the candidate region $b_i$ to each instruction token $\tau_{i,t}$ via the log-likelihood drop under visual perturbation:
\begin{equation}
    c_{i,t} = \log p_{i,t} - \log p_{i,t}^{\prime}.
    \label{eq:visual-information-gain}
\end{equation}
A larger $c_{i,t}$ indicates stronger visual support from $b_i$, reflecting higher semantic consistency with $\tau_{i,t}$. Since $c_{i,t}$ is unbounded, we apply a hyperbolic tangent transformation to obtain a bounded token-level semantic consistency score:
\begin{equation}
    s_{i,t}^{\mathrm{sem}}
    = \tanh\!\left(\frac{c_{i,t}}{2}\right)
    = \frac{p_{i,t}-p_{i,t}^{\prime}}{p_{i,t}+p_{i,t}^{\prime}}.
    \label{eq:token-semantic-score}
\end{equation}
This transformation preserves the sign and monotonic ordering of $c_{i,t}$ while mapping it to a bounded range.

However, when both $p_{i,t}$ and $p_{i,t}^{\prime}$ are extremely small, even a small absolute difference between them can yield a large $|s_{i,t}^{\mathrm{sem}}|$ despite low model confidence under both inputs. To suppress such unreliable token-level signals, we compute the logarithm of the combined probability mass $\ell_{i,t}$ for each token and set an adaptive threshold $\gamma_i$ at the $\rho$-quantile of these values within each sequence. We then obtain the token-level confidence weight $w_{i,t}$ using the sigmoid function $\sigmoid(\cdot)$:
\begin{align}
    \ell_{i,t}&=\log(p_{i,t}+p_{i,t}^{\prime}) \label{eq:logsum},\\
    \gamma_i&=\operatorname{Quantile}_{\rho}(\{\ell_{i,t}\}_{t=1}^T) \label{eq:quantile-gate}, \\
    w_{i,t}&=\sigmoid(\ell_{i,t}-\gamma_i). \label{eq:weight}
\end{align}

Finally, we compute the Semantic Consistency Score for $b_i$ by first weighting each token-level score with $w_{i,t}$ and then averaging across all tokens:
\begin{equation}
    s_i^{\mathrm{sem}} = \frac{1}{T}\sum_{t=1}^T w_{i,t}\cdot s_{i,t}^{\mathrm{sem}}. \label{eq:semantic-score}
\end{equation}

The quantile threshold is computed separately for each candidate region, allowing the confidence gate to adapt to the distribution of token-level confidence values within its sequence instead of relying on a fixed global threshold. With the original grounding instruction serving as the shared teacher-forced target for both visual inputs, $s_i^{\mathrm{sem}}$ measures how strongly the visual content within $b_i$ supports the grounding instruction, rather than the region's visual saliency alone.
\begin{figure}[!t]
\centering
\includegraphics[width=\linewidth]{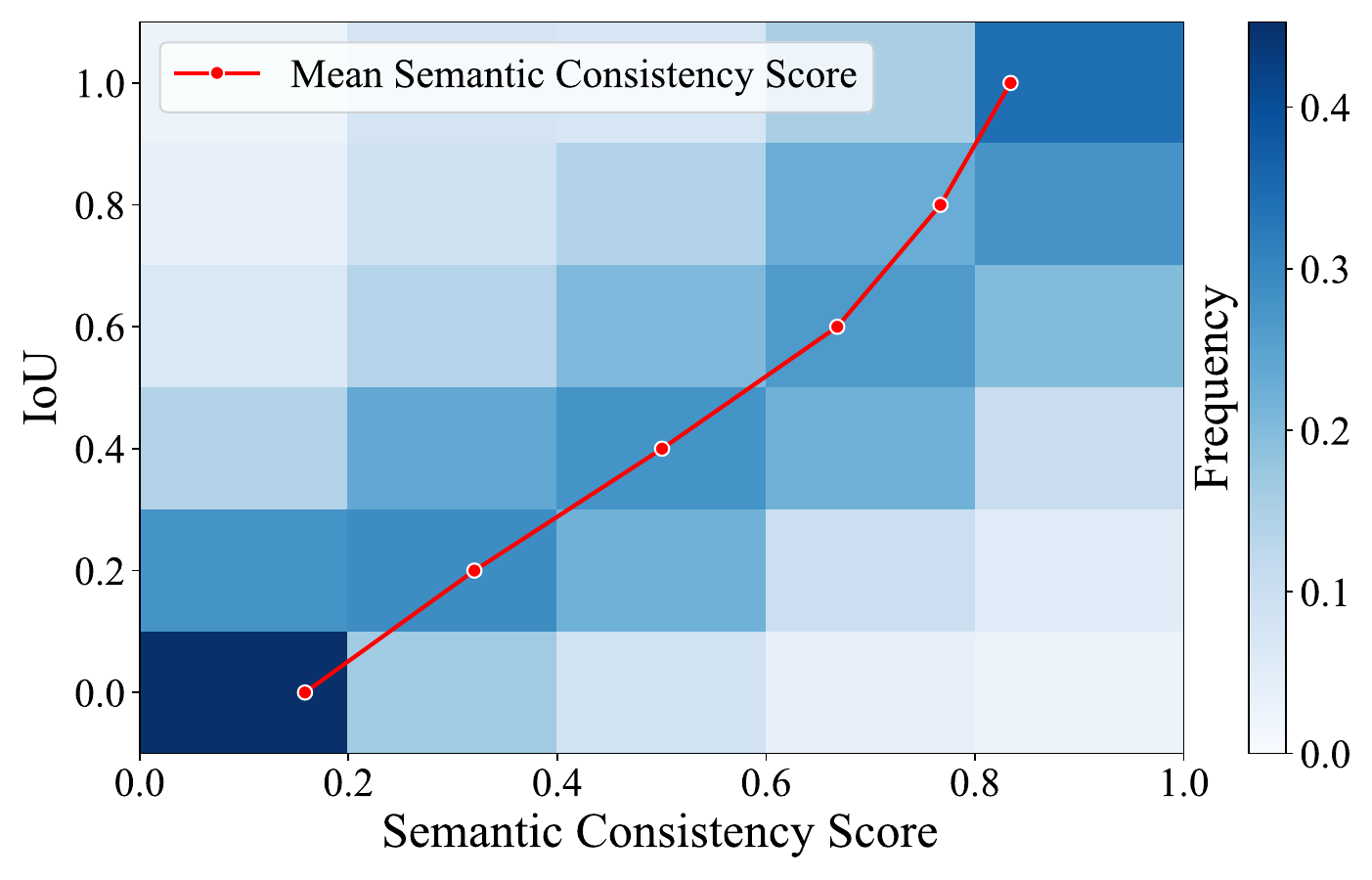}
\caption{Relationship between the Semantic Consistency Score and localization quality. The heatmap shows the frequency distribution of candidate boxes across IoU levels within each Semantic Consistency Score interval, while the red curve reports the mean score at each IoU level. Higher semantic consistency scores are consistently associated with higher-IoU predictions.}
\label{fig:semantic-score-analysis}
\end{figure}

We further \textbf{examine whether the Semantic Consistency Score reflects localization quality}, using candidate boxes with controlled ground-truth IoU. For each sample, we construct candidate boxes $b_{\mu}$ at predefined IoU levels $\mu = \operatorname{IoU}(b_{\mu}, b_{\mathrm{gt}}) \in \{0.0, 0.2, 0.4, 0.6, 0.8, 1.0\}$ and compute their corresponding scores $s_{\mu}^{\mathrm{sem}}$. After normalizing these scores, we examine the distribution of candidates across IoU levels within each score interval and compute the mean normalized score at each level. As shown in Fig.~\ref{fig:semantic-score-analysis}, higher score intervals contain a greater proportion of high-IoU candidates, and the mean normalized score increases consistently with IoU. Together, these observations confirm a positive association between semantic consistency and localization quality, supporting $s_i^{\mathrm{sem}}$ as a complementary signal from the visual referring perspective alongside $s_i^{\mathrm{spa}}$ for pseudo-label selection.

\subsubsection{Visual Perturbation Strategy}
\label{sec:visual-perturbation}
To construct the perturbed visual input $\tilde{I}_i^{\prime}$ for estimating visual information gain in $s_i^{\mathrm{sem}}$, we adopt a mean padding strategy that removes discriminative visual details within the candidate box $b_i=[x_1,y_1,x_2,y_2]$ while preserving its per-channel mean intensity to avoid unnatural high-contrast artifacts. Specifically, we define the set of pixels covered by $b_i$ as $\Omega_{b_i}=\{(x,y)\mid x_1\leq x\leq x_2,\;y_1\leq y\leq y_2\}$ and compute the mean pixel value of each channel within this region:
\begin{equation}
\mu_{i,c}=\frac{1}{|\Omega_{b_i}|}\sum_{(x,y)\in\Omega_{b_i}} I(x,y,c).
\label{eq:mean-pixel-value}
\end{equation}
For each channel $c$, we replace the corresponding pixel values within $b_i$ with $\mu_{i,c}$ while leaving all pixels outside the region unchanged. This perturbation suppresses fine-grained visual evidence within the candidate region while preserving the surrounding context and overall image structure.

\begin{tableorg}[!t]
\tablebodyfont
\caption{Visual referring prompt for general visual grounding.}
\label{tab:prompt-general}
\begin{tcolorbox}[colback=gray!10, colframe=black, boxrule=1.5pt, arc=3pt, before upper={\linespread{1.4}\selectfont}]
    \textbf{USER}: The red box marks a candidate region. Ignore the red border itself. \textbf{Describe only the visible content inside the red box using a short referring phrase}. Do not infer content that is masked, filled, blurred, or corrupted. \\
    \textbf{ASSISTANT}: \{\texttt{Instruction}\}.
\end{tcolorbox}
\end{tableorg}
\begin{tableorg}[!t]
\tablebodyfont
\caption{Visual referring prompt for GUI grounding.}
\label{tab:prompt-gui}
\begin{tcolorbox}[colback=gray!10, colframe=black, boxrule=1.5pt, arc=3pt, before upper={\linespread{1.4}\selectfont}]
    \textbf{USER}: The red box marks a candidate UI region. Ignore the red border itself. \textbf{Based only on the visible content inside the red box, write the most likely short user instruction that clicking/tapping this region would fulfill}. Do not infer masked, filled, blurred, or corrupted content. Output only one imperative instruction phrase. \\
    \textbf{ASSISTANT}: \{\texttt{Instruction}\}.
\end{tcolorbox}
\end{tableorg}

\subsubsection{Prompt Design for Visual Referring}\label{sec:prompt}
To compute the Semantic Consistency Score $s_i^{\mathrm{sem}}$ across different grounding scenarios, we design task-specific visual referring prompts $\psi$ tailored to the distinct characteristics of general visual grounding and GUI grounding, as shown in Table~\ref{tab:prompt-general} and Table~\ref{tab:prompt-gui}, respectively. In both templates, the placeholder ``\texttt{Instruction}'' is replaced with the original grounding instruction $\tau$ as the teacher-forced target sequence, enabling single-pass likelihood evaluation for each visual input without autoregressive decoding.

For general visual grounding, we use Referring Expression Comprehension (REC) as the representative setting to design the visual referring prompt. Given an image and a referring expression, REC requires the model to localize the described object with a bounding box. Accordingly, we formulate visual referring as its inverse task, Referring Expression Generation (REG), which maps a localized region back to a referring expression. Specifically, each candidate bounding box is used as a visual prompt, and the model is asked to describe the enclosed visual content with a concise referring expression.

For GUI grounding, natural language instructions typically specify an intended interaction with a target interface element rather than directly describing its visual appearance. Following the task formulation of ScreenSpot-v2~\citep{wu2025osatlas}, where each instruction is associated with a target UI region, we formulate visual referring as the inverse task that requires generating the corresponding user instruction from a candidate region. Specifically, we use each candidate bounding box as a visual prompt and ask the model to generate a concise instruction that could be fulfilled by clicking or tapping the enclosed UI element based solely on its visible content. This formulation aligns the likelihood evaluation with the functional semantics of the candidate region rather than its visual appearance alone, providing a more suitable signal for assessing semantic consistency with the original instruction.

\subsubsection{Pseudo-Label Construction and Policy Optimization}
\label{sec:pseudo-label-construction}
To jointly account for spatial consensus and semantic alignment, DualCon-VG combines the Spatial Consistency Score and the Semantic Consistency Score with equal weights to form a dual-consistency score $s_i$, and selects the highest-scoring candidate box as the pseudo-label $\hat{b}$:
\begin{align}
    s_i&=s_i^{\mathrm{sem}}+s_i^{\mathrm{spa}},\\
    g&=\arg\max_{i}s_i,\\
    \hat{b} &= b_g. 
\end{align}

Using $\hat{b}$ as the surrogate target, we assign each rollout a reward $r_i = R_{\mathrm{vg}}(b_i, \hat{b})$. By decoupling pseudo-label estimation from reward design, DualCon-VG allows $R_{\mathrm{vg}}$ to be instantiated directly with the standard reward function of each downstream grounding task. Concretely, we use an IoU-based reward, $R_{\mathrm{vg}}(b_i, \hat{b}) = \operatorname{IoU}(b_i, \hat{b})$, for GVG and adopt the reward function from GUI-G1~\citep{zhou2025guig} for GUI grounding to account for its distinct task objective. We then compute group-relative advantages from these rewards according to Eq.~\ref{eq:grpo-advantage} and update the policy using the GRPO objective defined in Eq.~\ref{eq:grpo}.

\section{Experiments}
\label{sec:experiments}
\subsection{Experimental Setup}
\label{sec:experimental-setup}
\subsubsection{Implementation Details}
We build DualCon-VG upon the VLM-R1~\citep{shen2025vlm} framework using Qwen2.5-VL-3B-Instruct~\citep{bai2025qwen25vltechnicalreport} as the base model. For TTRL on GVG, we randomly sample $N=256$ unlabeled instances from each test set, whereas for GUI grounding we follow the data setup of GUI-RCPO~\citep{du2026test}. During adaptation, the policy generates $G=16$ rollouts per input with a sampling temperature of 1.0, and the quantile parameter of the Semantic Consistency Score is fixed at $\rho=0.25$ across all datasets. Unless otherwise specified, the model is adapted for three epochs with a global batch size of 8, a learning rate of $1\times10^{-6}$, and a KL penalty coefficient of $\beta=0.04$. All experiments are conducted on 4 NVIDIA A100 (80 GB) GPUs with DeepSpeed~\citep{rasley2020deepspeed} for efficient distributed training.

\subsubsection{Benchmarks}
We evaluate DualCon-VG on benchmarks for both GVG and GUI grounding. For GVG, we evaluate DualCon-VG on RefCOCOs~\citep{yu2016modeling, mao2016generation}, comprising RefCOCO, RefCOCO+, and RefCOCOg, as well as GroundingSuite~\citep{hu2025groundingsuite}. To assess its applicability to GUI grounding, we further evaluate DualCon-VG on ScreenSpot~\citep{cheng2024seeclick}, ScreenSpot-v2~\citep{wu2025osatlas}, and ScreenSpot-Pro~\citep{li2025screenspot}, which cover diverse interface layouts and grounding scenarios.

\subsubsection{Evaluation Metrics}
For GVG, we report Accuracy@0.5, defined as the percentage of samples for which the predicted bounding box has an IoU greater than 0.5 with the ground-truth box. For GUI grounding, we follow standard evaluation protocols and report grounding accuracy, defined as the proportion of samples for which the center of the predicted bounding box lies within the corresponding ground-truth box~\citep{cheng2024seeclick,du2026test}.

\subsection{Main Results}
\label{sec:main-results}
\begin{table*}[!t]
\tablebodyfont
\caption{Main results on RefCOCOs. DualCon performs selection without updating the policy model, while DualCon-GRPO is adapted on 256 unlabeled samples. DualCon-GRPO performs comparably to the larger VisionReasoner-7B trained using GRPO with labeled data. \textbf{Bold}: best, \underline{underline}: second best.}
\label{tab:refcoco-results}
\setlength{\tabcolsep}{10pt}
\resizebox{\linewidth}{!}
{
\begin{tabular}{lccccccc}
\toprule
\multirow{2}{*}{\textbf{Method}} & \multicolumn{2}{c}{\textbf{RefCOCO}} & \multicolumn{2}{c}{\textbf{RefCOCO+}} & \multicolumn{2}{c}{\textbf{RefCOCOg}} & \multirow{2}{*}{\textbf{Sum}} \\
\cmidrule(lr){2-3}\cmidrule(lr){4-5}\cmidrule(lr){6-7}
& val & testA & val & testA & val & test \\
\midrule
VGTR~\citep{du2022visual} & 79.3 & 82.2 & 64.4 & 70.9 & 66.8 & 67.3 & 430.9 \\
TransVG~\citep{deng2021transvg} & 81.0 & 82.7 & 64.8 & 70.7 & 68.7 & 67.7 & 435.6 \\
RefTR~\citep{li2021referring} & 85.7 & 88.7 & 77.6 & 82.3 & 79.3 & 80.0 & 493.6 \\
MDETR~\citep{kamath2021mdetr} & 86.8 & 89.6 & 79.5 & 84.1 & 81.6 & 80.9 & 502.5 \\
GLIP-T~\citep{li2022grounded} & 50.4 & 54.3 & 49.5 & 52.8 & 66.1 & 66.9 & 340.0 \\
G-DINO-T~\citep{liu2024grounding} & 89.2 & 91.9 & 81.1 & 87.4 & 84.2 & 84.9 & 518.7 \\
DQ-DETR~\citep{liu2023dq} & 88.6 & 91.0 & 81.7 & 86.2 & 82.8 & 83.4 & 513.7 \\
\midrule
Pseudo-Q~\citep{jiang2022pseudoq} & 56.0 & 58.3 & 38.9 & 45.1 & 46.3 & 47.4 & 292.0 \\ 
Omni-Q~\citep{wang2024omniq} & 67.4 & 71.6 & 46.2 & 51.7 & 63.6 & 62.4 & 362.9 \\ 
CPL~\citep{liu2023confidenceaware} & 70.7 & 74.6 & 51.8 & 58.3 & 60.2 & 60.1 & 375.7 \\ 
SVCR~\citep{xu2026structured} & 74.5 & 76.9 & 56.4 & 64.2 & -- & -- & -- \\ 
\midrule
Shikra-7B~\citep{chen2023shikra} & 87.0 & 90.6 & 81.6 & 87.4 & 82.3 & 82.2 & 511.1 \\
InternVL2-8B~\citep{chen2024far} & 87.1 & 91.1 & 79.8 & 87.9 & 82.7 & 82.7 & 511.3 \\
VisionReasoner-7B~\citep{liu2026visionreasoner} & 89.1 & 91.0 & \textbf{85.0} & 87.6 & \textbf{87.6} & \textbf{88.5} & \textbf{528.8} \\
\midrule
Qwen2.5-VL-3B-Instruct\textsuperscript{*} & 89.2 & 92.1 & 82.9 & 88.7 & 85.1 & 85.5 & 523.5 \\
\rowcolor{gray!15}
\textbf{w/ DualCon} & \underline{89.5} & \underline{92.2} & 83.3 & \underline{89.0} & 85.6 & 85.6 & 525.2 \resup{+1.7} \\
\rowcolor{green!15}
\textbf{w/ DualCon-GRPO} & \textbf{90.0} & \textbf{92.4} & \underline{83.9} & \textbf{89.4} & \underline{86.1} & \underline{86.0} & \underline{527.8} \resup{+4.3} \\
\bottomrule
\end{tabular}}
\par\vspace{3pt}
{\raggedright\tablefootnotefont\textsuperscript{*} denotes results reproduced using the provided model weights.\par}
\end{table*}

\begin{table*}[!t]
\tablebodyfont
\caption{Main results on GroundingSuite. DualCon-VG is adapted using 256 unlabeled samples. \textbf{Bold}: best, \underline{underline}: second best.}
\label{tab:groundingsuite-results}
\setlength{\tabcolsep}{9pt}
\resizebox{\textwidth}{!}
{
\begin{tabular}{lccccc}
\toprule
\multirow{2}{*}{\textbf{Method}} & \multicolumn{5}{c}{\textbf{GroundingSuite}} \\
\cmidrule(lr){2-6}
    & Stuff & Part & Multi & Single & All \\
\midrule
Gemini-1.5-Pro~\citep{team2024gemini} & 86.7 & \textbf{58.5} & 61.7 & \textbf{77.3} & \textbf{74.3} \\
GPT-4o~\citep{hurst2024gpt} & 42.2 & 2.0 & 15.3 & 6.1 & 17.3 \\
\midrule
InternVL3-8B~\citep{zhu2025internvl3}  & 77.3 & 8.4 & 56.6 & 46.5 & 52.3 \\
DeepSeek-VL2~\citep{wu2024deepseek} & 86.5 & 12.7 & \underline{64.8} & 51.2 & 60.8 \\
Ferret-13B~\citep{you2024ferret} & 80.6 & 21.3 & 58.0 & 46.6 & 55.1 \\
\midrule
Qwen2.5-VL-3B-Instruct\textsuperscript{*} & \underline{94.0} & \underline{31.9} & 62.2 & 66.9 & 69.0 \\
\rowcolor{green!15}
DualCon-VG & \textbf{96.1} \resup{+2.1} & 30.8 \resd{-1.1} & \textbf{78.3} \resup{+16.1} & \underline{67.5} \resup{+0.6} & \underline{73.0} \resup{+4.0} \\
\bottomrule
\end{tabular}}
\par\vspace{3pt}
{\raggedright\tablefootnotefont\textsuperscript{*} denotes results reproduced using the provided model weights.\par}
\end{table*}

\subsubsection{Results on General Visual Grounding}
\label{sec:results-gvg}
\textbf{Results on RefCOCOs.} Referring Expression Comprehension (REC) is a representative task in GVG, with RefCOCOs serving as widely used benchmarks. We evaluate DualCon-VG on the RefCOCOs benchmarks against a broad range of baselines, spanning supervised specialized models (VGTR~\citep{du2022visual}, TransVG~\citep{deng2021transvg}, RefTR~\citep{li2021referring}, MDETR~\citep{kamath2021mdetr}, GLIP~\citep{li2022grounded}, GroundingDINO~\citep{liu2024grounding}, and DQ-DETR~\citep{liu2023dq}), box-label-free methods under unsupervised or weakly supervised settings (Pseudo-Q~\citep{jiang2022pseudoq}, Omni-Q~\citep{wang2024omniq}, CPL~\citep{liu2023confidenceaware}, and SVCR~\citep{xu2026structured}), and multimodal large language models (Shikra~\citep{chen2023shikra}, InternVL2-8B~\citep{chen2024far}, Qwen2.5-VL-3B-Instruct~\citep{bai2025qwen25vltechnicalreport}, and VisionReasoner~\citep{liu2026visionreasoner}). We further evaluate two complementary test-time variants of DualCon-VG, namely DualCon and DualCon-GRPO (referred to simply as DualCon-VG in all subsequent experiments). DualCon samples multiple responses at inference time and directly selects the highest-scoring box as the final prediction without parameter updates, whereas DualCon-GRPO uses the selected box as a pseudo-label to compute IoU-based rewards for all sampled boxes and performs GRPO-based test-time adaptation.

The results in Table~\ref{tab:refcoco-results} show that DualCon improves grounding performance over greedy decoding without updating model parameters, validating the effectiveness of dual consistency across spatial and semantic perspectives for candidate selection. DualCon-GRPO further improves performance through GRPO-based policy optimization on only 256 unlabeled samples using dual-consistency-selected pseudo-labels, exceeding Qwen2.5-VL-3B-Instruct by 4.3 points under greedy decoding. It also achieves performance comparable to the larger VisionReasoner-7B, which is optimized through GRPO using labeled data. Overall, these results demonstrate the effectiveness and data efficiency of DualCon-VG, which consistently improves grounding performance at test time without ground-truth labels.

\textbf{Results on GroundingSuite.} We further evaluate DualCon-VG on the multi-granular GroundingSuite benchmark~\citep{hu2025groundingsuite}, comparing it against both closed-source models (Gemini-1.5-Pro~\citep{team2024gemini} and GPT-4o~\citep{hurst2024gpt}) and open-source models (InternVL3-8B~\citep{zhu2025internvl3}, DeepSeek-VL2~\citep{wu2024deepseek}, Ferret-13B~\citep{you2024ferret}, and Qwen2.5-VL-3B-Instruct~\citep{bai2025qwen25vltechnicalreport}). As shown in Table~\ref{tab:groundingsuite-results}, using only 256 unlabeled test samples, DualCon-VG consistently improves performance across most subsets, boosting overall accuracy by 4.0\% over Qwen2.5-VL-3B-Instruct and approaching the closed-source Gemini-1.5-Pro. In particular, it delivers a notable 16.1\% improvement on multi-object grounding. These results highlight the strong generalization ability of DualCon-VG across diverse GVG scenarios and its capacity to yield substantial gains from only a small number of unlabeled samples.
\begin{table*}[!t]
    \tablebodyfont
    \caption{Comparison of DualCon-VG and GUI-RCPO in GUI grounding accuracy on ScreenSpot-v2 (\textbf{SSv2}), ScreenSpot (\textbf{SSv1}), and ScreenSpot-Pro (\textbf{SSPro}). \textbf{Bold}: best, \underline{underline}: second best.}
    \label{tab:gui-grounding}
    \setlength{\tabcolsep}{5pt}
    \resizebox{\textwidth}{!}
    {
    \begin{tabular}{lccccccccc}
    \toprule
    \multirow{2}{*}{\textbf{Method}} & \multicolumn{2}{c}{\textbf{SSv2.Mobile}} & \multicolumn{2}{c}{\textbf{SSv2.Desktop}} & \multicolumn{2}{c}{\textbf{SSv2.Web}} & \multirow{2}{*}{\textbf{SSv2.avg}} & \multirow{2}{*}{\textbf{SSv1.avg}} & \multirow{2}{*}{\textbf{SSPro.avg}} \\
    \cmidrule(lr){2-3}\cmidrule(lr){4-5}\cmidrule(lr){6-7}
    & Text & Icon & Text & Icon & Text & Icon \\
    \midrule
    Qwen2.5-VL-3B-Instruct & 97.67 & 75.92 & 85.56 & 59.52 & 84.64 & 65.82 & 80.11 & 76.97 & 20.18 \\
    GUI-RCPO & \underline{98.06} & \textbf{81.68} & \underline{91.11} & \underline{65.08} & \underline{90.71} & \textbf{73.42} & \underline{85.14} & \underline{82.47} & \underline{24.67} \\
    \rowcolor{green!15}
    DualCon-VG & \textbf{98.97} & \underline{79.62} & \textbf{95.36} & \textbf{74.29} & \textbf{91.03} & \underline{72.41} & \textbf{86.79} & \textbf{83.88} & \textbf{31.18} \\
    \bottomrule
    \end{tabular}}
\end{table*}
\begin{table}[!t]
    \centering
    \setlength{\tabcolsep}{1pt}
    \caption{Comparison between GUI-RCPO and DualCon-VG on general visual grounding.}
    {
    \begin{tabular}{lccc}
    \toprule
    \textbf{Method} & \textbf{RefCOCO} & \textbf{RefCOCO+} & \textbf{RefCOCOg} \\
    \midrule
    Base & 89.2 & 82.9 & 85.1 \\
    w/ GUI-RCPO & 18.9 & 14.5 & 1.7 \\
    \rowcolor{green!15}
    w/ DualCon-VG & \textbf{90.0} & \textbf{83.9} & \textbf{86.1} \\
    \bottomrule
    \end{tabular}}
    \label{tab:rcpo-comparison}
\end{table}
\begin{figure*}[!t]
    \centering
    \setlength{\abovecaptionskip}{1pt}
    \includegraphics[width=\textwidth]{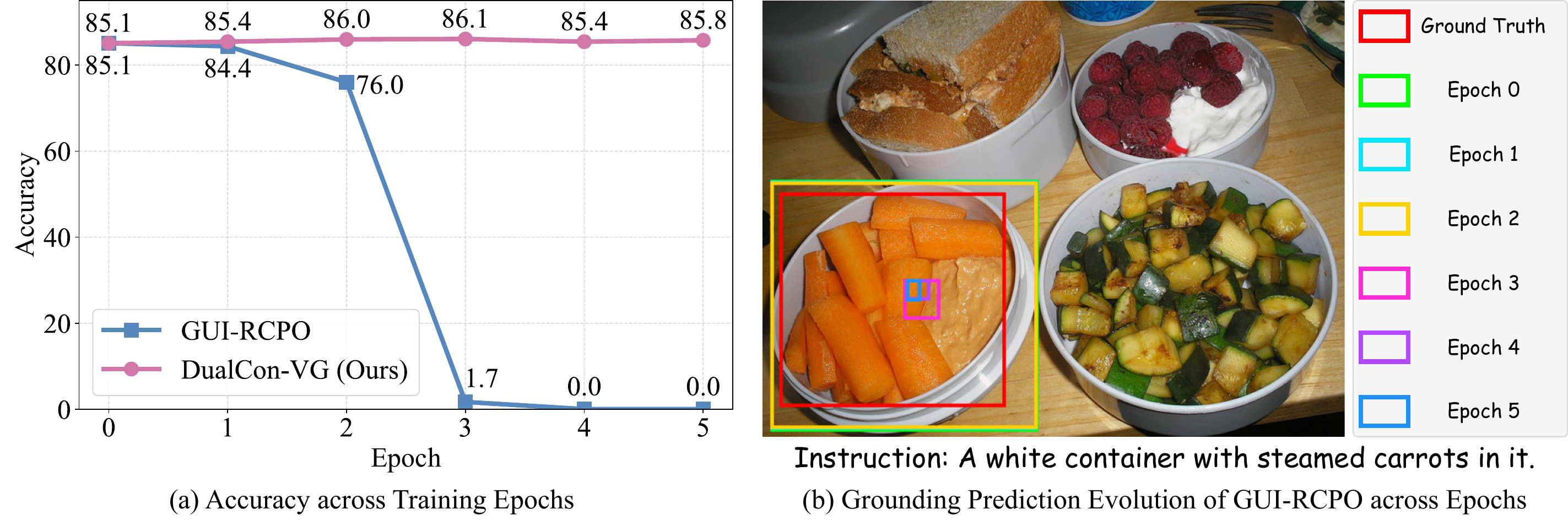}
    \caption{Visualization of the limitations of the GUI-RCPO reward in general visual grounding. \textbf{(a)} Accuracy of GUI-RCPO and DualCon-VG across training epochs on the RefCOCOg validation split. \textbf{(b)} Evolution of GUI-RCPO grounding predictions during training.}
    \label{fig:rcpo}
\end{figure*}
\begin{figure*}[!t]
    \centering
    \includegraphics[width=\textwidth]{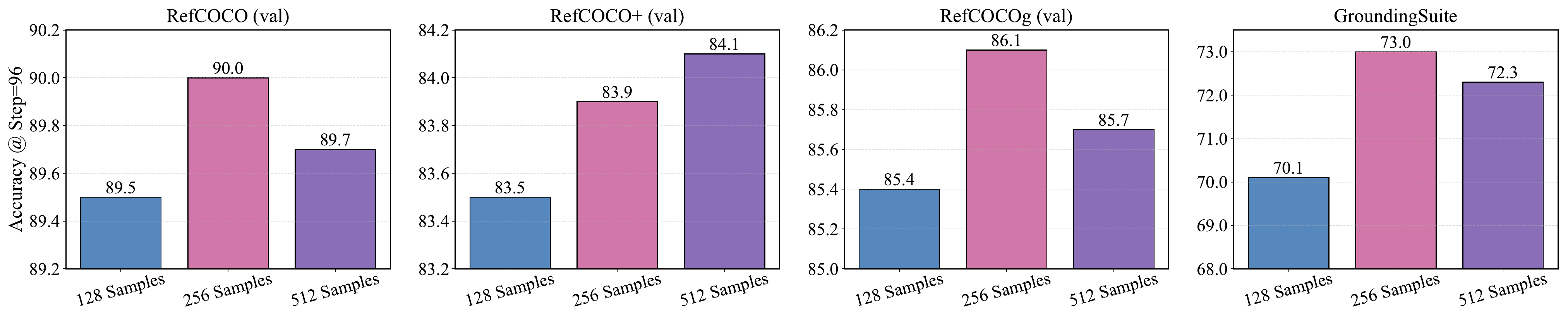}
    \caption{Effect of adaptation sample size on DualCon-VG, evaluated on the RefCOCOs validation splits and GroundingSuite with optimization fixed at 96 steps.}
    \label{fig:adaptation-samples}
\end{figure*}

\subsubsection{Results on GUI Grounding}
\label{sec:results-gui}
GUI grounding is a specialized visual grounding task that enables agents to interact with digital interfaces through natural language instructions. Whereas general visual grounding is commonly evaluated using IoU-based localization accuracy, GUI grounding typically considers a prediction correct when the center of the predicted box falls within the ground-truth box. To evaluate the applicability of DualCon-VG to GUI grounding, we compare it with the recent TTRL-based method GUI-RCPO~\citep{du2026test} on ScreenSpot, ScreenSpot-v2, and ScreenSpot-Pro. Following GUI-RCPO, we perform test-time reinforcement learning on ScreenSpot-v2 with a sampling temperature of 1.0 while retaining the remaining training hyperparameters under a 4-GPU configuration. Since the objective of GUI grounding differs from that of GVG, we adopt the reward function tailored to this task from GUI-G1~\citep{zhou2025guig} to derive rewards from the selected pseudo-labels.

As shown in Table~\ref{tab:gui-grounding}, DualCon-VG improves over the base model by 6.68\% on ScreenSpot-v2 and also consistently outperforms GUI-RCPO, with accuracy gains of 1.41\%, 1.65\%, and 6.51\% on ScreenSpot, ScreenSpot-v2, and ScreenSpot-Pro, respectively. These gains, particularly the substantial improvement on ScreenSpot-Pro, confirm the effectiveness of spatial-semantic dual consistency for reliable pseudo-label selection in GUI grounding. They also highlight the robustness of DualCon-VG across diverse interface scenarios and benchmarks, enabling efficient test-time adaptation to downstream visual grounding tasks.
\subsubsection{Comparison with GUI-RCPO on General Visual Grounding}
\label{sec:comparison-with-trl}

GUI-RCPO~\citep{du2026test} is the TTRL method most closely related to our work, although it is tailored specifically to GUI grounding. To further demonstrate the advantage of DualCon-VG on GVG, we compare both methods under the same experimental setup on the RefCOCOs validation splits.

As shown in Table~\ref{tab:rcpo-comparison}, directly optimizing the policy with the GUI-RCPO reward substantially degrades performance on GVG. Tracking the training dynamics and prediction evolution on the RefCOCOg validation split, as illustrated in Fig.~\ref{fig:rcpo}, further reveals that GUI-RCPO rapidly collapses from 85.1\% to nearly 0.0\% accuracy as its predicted boxes progressively shrink toward compact regions. This failure stems from a fundamental mismatch between the GUI-RCPO reward design and the GVG objective. Specifically, by rewarding overlap with intersection regions across multiple rollouts, GUI-RCPO favors overly compact boxes that satisfy the center-based criterion of GUI grounding but fail to capture the full target extent. In contrast, DualCon-VG selects a complete candidate box as the pseudo-label via spatial-semantic dual consistency, thereby avoiding box collapse and remaining well aligned with the localization requirements of GVG.

\subsection{Analysis of Adaptation Data}
\label{sec:impact-analysis-of-adaptation-data}

\subsubsection{Effect of Different Sample Sizes}
\label{sec:effect-of-different-sample-sizes}
\textbf{Fixed Optimization Steps.} On the RefCOCOs validation splits and GroundingSuite, we examine how adaptation sample size affects performance under a fixed budget of 96 optimization steps. As shown in Fig.~\ref{fig:adaptation-samples}, using 256 samples yields the best overall performance across all benchmarks. With only 128 samples, repeated optimization over a smaller adaptation set may cause the policy to overfit to this subset. In contrast, using 512 samples results in fewer training epochs under the same optimization budget, which may limit the extent of adaptation.

\textbf{Fixed Training Epochs.} We further evaluate the effect of the number of adaptation samples on GroundingSuite while fixing training at three epochs across $N \in \{256, 512, 1024\}$ under identical hyperparameter settings. As shown in Table~\ref{tab:samples}, the performance gains of DualCon-VG follow a non-monotonic trend as $N$ increases, peaking at $N = 512$ with a substantial 13.5\% improvement in overall accuracy over the base model before narrowing to a modest 0.5\% gain at $N = 1024$. This indicates that indiscriminately increasing the number of unlabeled adaptation samples with a fixed number of epochs does not \mbox{monotonically} improve performance. While moderate sample sizes with $N \le 512$ yield pronounced gains, larger sample counts entail substantially more optimization steps and can lead to performance degradation, as exemplified by part-level grounding accuracy dropping to 10.1\% at $N = 1024$. This observation aligns with prior TTRL studies in text reasoning~\citep{he2026far}, indicating an inherent limitation of intrinsic-reward-driven TTRL methods.

Overall, to balance adaptation performance, data efficiency, and optimization cost across benchmarks, we adopt $N = 256$ unlabeled samples with three training epochs as our default setting in the main experiments.
\begin{table}[!t]
    \centering
    \caption{Effect of adaptation sample size on DualCon-VG, evaluated on GroundingSuite with training fixed at three epochs. The highlighted row indicates the default setting used in the main experiments.}
    \label{tab:samples}
    \setlength{\tabcolsep}{4pt}
    \begin{tabular}{lccccc}
    \toprule
    \multirow{2}{*}{\textbf{Method}} & \multicolumn{5}{c}{\textbf{GroundingSuite}} \\
    \cmidrule(lr){2-6}
       & Stuff & Part & Multi & Single & All \\
    \midrule
    Base & 94.0 & 31.9 & 62.2 & 66.9 & 69.0 \\
    \midrule
    \rowcolor{green!15}
    $N=256$ & 96.1 & 30.8 & 78.3 & 67.5 & 73.0 \resup{+4.0} \\
    $N=512$ & \textbf{96.9} & \textbf{56.3} & \textbf{89.3} & \textbf{77.1} & \textbf{82.5} \resup{+13.5} \\
    $N=1024$ & 96.1 & 10.1 & 78.2 & 65.1 & 69.5 \resup{+0.5} \\
    \bottomrule
    \end{tabular}
\end{table}
\begin{table}[!t]
    \centering
    \caption{Effect of different adaptation subsets on DualCon-VG, evaluated on GroundingSuite using 256 unlabeled test samples per subset. The highlighted row indicates the subset used in the main experiments.}
    \label{tab:subsets}
    \setlength{\tabcolsep}{5pt}
    {
    \begin{tabular}{lccccc}
    \toprule
    \multirow{2}{*}{\textbf{Method}} & \multicolumn{5}{c}{\textbf{GroundingSuite}} \\
    \cmidrule(lr){2-6}
       & Stuff & Part & Multi & Single & All \\
    \midrule
    Base & 94.0 & 31.9 & 62.2 & 66.9 & 69.0 \\
    \midrule
    \rowcolor{green!15}
    Subset 1 & 96.1 & 30.8 & \textbf{78.3} & 67.5 & 73.0 \resup{+4.0} \\
    Subset 2 & \textbf{96.4} & \textbf{41.5} & 74.3 & \textbf{71.6} & \textbf{75.3} \resup{+6.3} \\
    Subset 3 & 96.0 & 27.9 & 72.8 & 67.1 & 71.4 \resup{+2.4} \\
    \bottomrule
    \end{tabular}
    }
\end{table}
\begin{table*}[!t]
    \tablebodyfont
    \caption{Performance comparison on general VQA tasks. All results are evaluated under the exact-matching protocol.}
    \label{tab:general-vqa}
    \setlength{\tabcolsep}{12pt}
    \resizebox{\textwidth}{!}
    {
    \begin{tabular}{lcccc}
    \toprule
    \textbf{Method} & \textbf{MMBench-EN} & \textbf{MMBench-CN} & \textbf{RealWorldQA} & \textbf{MMStar} \\
    \midrule
    Qwen2.5-VL-3B-Instruct\textsuperscript{*} & \textbf{76.5} & \textbf{76.9} & 65.1 & \textbf{52.8} \\
    \rowcolor{green!15}
    DualCon-VG & \textbf{76.5} & \textbf{76.9} & \textbf{66.5} & 52.6 \\
    \bottomrule
    \end{tabular}
    }
    \par\vspace{3pt}
    {\raggedright\tablefootnotefont\textsuperscript{*} denotes results reproduced using the provided model weights.\par}
\end{table*}
\begin{table*}[!t]
    \tablebodyfont
    \caption{Generalization to a more advanced base model. Our DualCon-VG consistently improves the performance of Qwen3-VL-4B-Instruct, demonstrating its effectiveness on a stronger backbone.}
    \label{tab:base-model}
    \setlength{\tabcolsep}{7pt}
    \resizebox{\linewidth}{!}
    {
    \begin{tabular}{lcccccccc}
    \toprule
    \multirow{2}{*}{\textbf{Method}} & \multicolumn{5}{c}{\textbf{GroundingSuite}} & \multirow{2}{*}{\textbf{SSv2.avg}} &  \multirow{2}{*}{\textbf{SSv1.avg}} & \multirow{2}{*}{\textbf{SSPro.avg}} \\
    \cmidrule(lr){2-6}
        & Stuff & Part & Multi & Single & All &  &  & \\
    \midrule
    Qwen3-VL-4B-Instruct\textsuperscript{*} & 95.3 & 24.6 & \textbf{77.5} & 67.0 & 71.7 & 85.85 & 82.78 & 43.07 \\
    \rowcolor{green!15}
    DualCon-VG & \textbf{96.2} & \textbf{25.3} & 76.5 & \textbf{69.9} & \textbf{73.0} & \textbf{88.52} & \textbf{85.38} & \textbf{47.82} \\
    \bottomrule
    \end{tabular}}
    \par\vspace{3pt}
    {\raggedright\tablefootnotefont\textsuperscript{*} denotes results reproduced using the provided model weights.\par}
\end{table*}
\begin{table}[!t]
    \centering
    \setlength{\tabcolsep}{3pt}
    \caption{Computational overhead comparison between label-based GRPO and DualCon-VG.}
    \label{tab:computational-overhead}
    \begin{tabular}{lcc}
    \toprule
    \textbf{Method} & \textbf{Time (s/step)} & \textbf{Memory (GiB)} \\
    \midrule
    Label-based GRPO & 17.54 & 42.70\\
    \rowcolor{green!15}
    DualCon-VG & 21.74 & 46.56  \\
    \bottomrule
    \end{tabular}
\end{table}
\begin{table*}[!t]
    \tablebodyfont
    \caption{Ablation study on the dual consistency scores in DualCon-VG. Combining spatial and semantic consistency achieves the best performance across all benchmarks, confirming their complementarity.}
    \label{tab:components}
    \centering
    \resizebox{\textwidth}{!}
    {
    \begin{tabular}{lccccccc}
    \toprule
    \textbf{Method} & \textbf{Semantic} & \textbf{Spatial} & \textbf{RefCOCO} & \textbf{RefCOCO+} & \textbf{RefCOCOg} & \textbf{SSv2.avg} & \textbf{SSPro.avg} \\
    \midrule
    Base & & & 89.2 & 82.9 & 85.1 & 80.11 & 20.18 \\
    Semantic only & \ding{51} & & 89.4 & 83.7 & 85.4 & 81.76 & 24.48 \\
    Spatial only & & \ding{51} & 89.7 & 83.4 & 85.9 & 86.40 & 28.08 \\
    \rowcolor{green!15}
    DualCon-VG & \ding{51} & \ding{51} & \textbf{90.0} & \textbf{83.9} & \textbf{86.1} & \textbf{86.79} & \textbf{31.18} \\
    \bottomrule
    \end{tabular}}
\end{table*}
\begin{figure*}[!t]
\centering
\setlength{\abovecaptionskip}{1pt}
    \includegraphics[width=\textwidth]{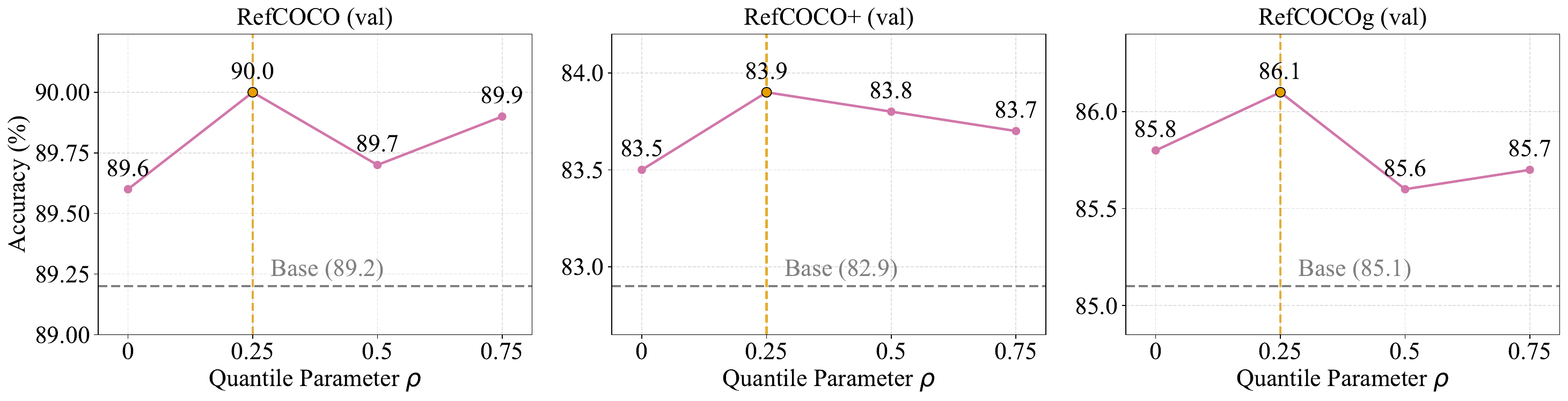}
    \caption{Accuracy on the RefCOCOs validation splits across different values of $\rho$. The gray horizontal dashed lines denote the base model performance, and the golden-orange vertical dashed lines indicate the default setting ($\rho=0.25$) used in the main experiments.}
    \label{fig:ablation-rho}
\end{figure*}
\begin{SCtable*}[0.8][!t]
\tablebodyfont
    \centering
    \caption{Performance comparison of different perturbation strategies. The highlighted row indicates the setting used in the main experiments.}
    \label{tab:perturbation}
    \resizebox{0.75\textwidth}{!}
    {
    \begin{tabular}{lcccc}
    \toprule
    \textbf{Strategy} & \textbf{RefCOCO} & \textbf{RefCOCO+} & \textbf{RefCOCOg} & \textbf{GroundingSuite} \\
    \midrule
    Base & 89.2 & 82.9 & 85.1 & 69.0 \\
    \midrule
    \rowcolor{green!15}
    Mean Padding & \textbf{90.0} & \textbf{83.9} & \textbf{86.1}&\textbf{73.0} \\
    Zero Padding & \textbf{90.0} & 83.7 & 85.5 & 71.0\\
    Gaussian Blur & 89.5 & \textbf{83.9} & 85.7 & 71.2\\
    \bottomrule
    \end{tabular}
    }
\end{SCtable*}

\subsubsection{Effect of Different Adaptation Subsets}
\label{sec:effect-of-different-adaptation-subsets}
We investigate the effect of different adaptation subsets on DualCon-VG by randomly sampling three subsets from GroundingSuite, each containing 256 unlabeled test samples. As shown in Table~\ref{tab:subsets}, DualCon-VG consistently and substantially enhances visual grounding performance across all subsets, improving average overall accuracy by 4.2\% over the base model. These results demonstrate that DualCon-VG is robust to random sampling variations in the adaptation data and yields reliable performance improvements, further validating its effectiveness.
\subsection{Preservation of General Image Understanding}\label{sec:preservation-of-general-image-understanding}
To examine whether grounding-specific adaptation with DualCon-VG compromises the base model's general image understanding capabilities, we evaluate the model adapted on GroundingSuite across three representative general Visual Question Answering (VQA) benchmarks, namely MMBench~\citep{liu2025mmbench}, RealWorldQA~\citep{xai2024realworldqa}, and MMStar~\citep{chen2024we}, using the open-source VLMEvalKit toolkit~\citep{duan2024vlmevalkit}. As shown in Table~\ref{tab:general-vqa}, DualCon-VG largely preserves general multimodal understanding, maintaining identical accuracy on MMBench-EN and MMBench-CN, showing negligible variation on MMStar, and even yielding a 1.4\% improvement on RealWorldQA. This preservation can be attributed to the lightweight adaptation of DualCon-VG, which requires only a small number of optimization steps on 256 unlabeled samples and thus avoids noticeable drift in general vision-language capabilities while enhancing visual grounding.

\subsection{Generalization to a More Advanced Base Model}\label{sec:ablations-backbone}
We further examine whether DualCon-VG remains effective on larger and more recent backbones by evaluating it with Qwen3-VL-4B-Instruct~\citep{bai2025qwen3} as the base model on GroundingSuite for GVG and the ScreenSpot series benchmarks for GUI grounding. As shown in Table~\ref{tab:base-model}, even when built upon a stronger backbone with superior native grounding capabilities, DualCon-VG consistently improves overall performance across all benchmarks, including gains of 1.3\% on GroundingSuite and 4.75\% on ScreenSpot-Pro. These results demonstrate that DualCon-VG generalizes well to stronger and more recent backbones rather than relying on a specific base model.
\begin{table}[!t]
\tablebodyfont
\centering
\caption{Ablation study on training epochs. The highlighted column indicates the setting used in the main experiments.}
\label{tab:epochs}
\setlength{\tabcolsep}{3.5pt}
\begin{tabular}{lccc>{\columncolor{green!15}}ccc}
\toprule
\textbf{Dataset} & 0 & 1 & 2 & 3 & 4 & 5 \\
\midrule
RefCOCO (val) & 89.2 & 89.6 & 89.6 & 90.0 & \textbf{90.1} & 90.0 \\
RefCOCO+ (val) & 82.9 & 83.5 & 83.8 & 83.9 & \textbf{84.0} & \textbf{84.0} \\
RefCOCOg (val) & 85.1 & 85.4 & 86.0 & \textbf{86.1} & 85.4 & 85.8 \\
\bottomrule
\end{tabular}
\end{table}
\begin{figure*}[!t]
    \centering
    \includegraphics[width=\textwidth]{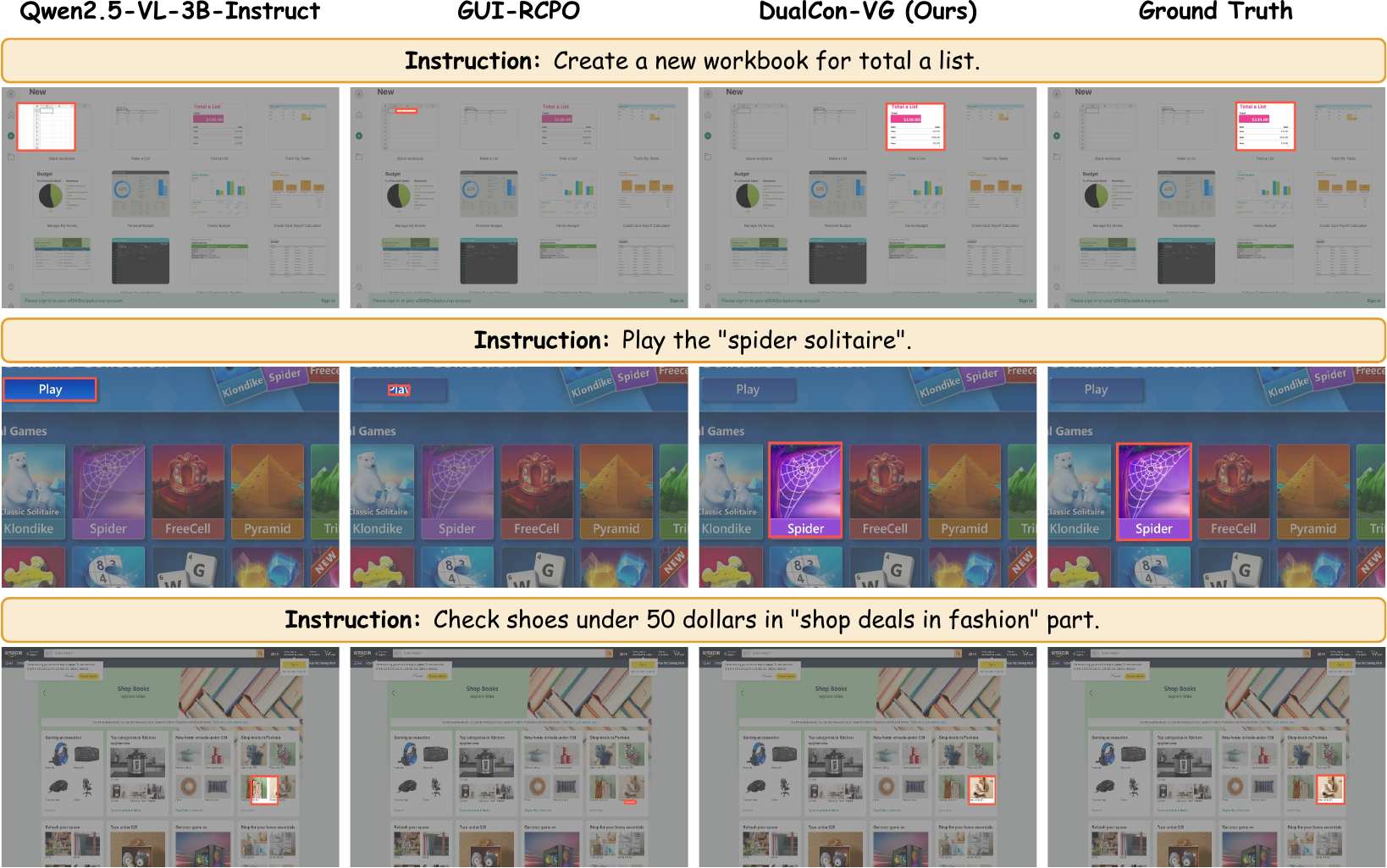}
    \caption{Comparing methods for GUI grounding on ScreenSpot-v2, including Qwen2.5-VL-3B-Instruct~\citep{bai2025qwen25vltechnicalreport}, GUI-RCPO~\citep{du2026test}, and DualCon-VG (Ours).}
    \label{fig:gui-comparison}
\end{figure*}

\begin{figure*}[!t]
    \centering
    \includegraphics[width=\textwidth]{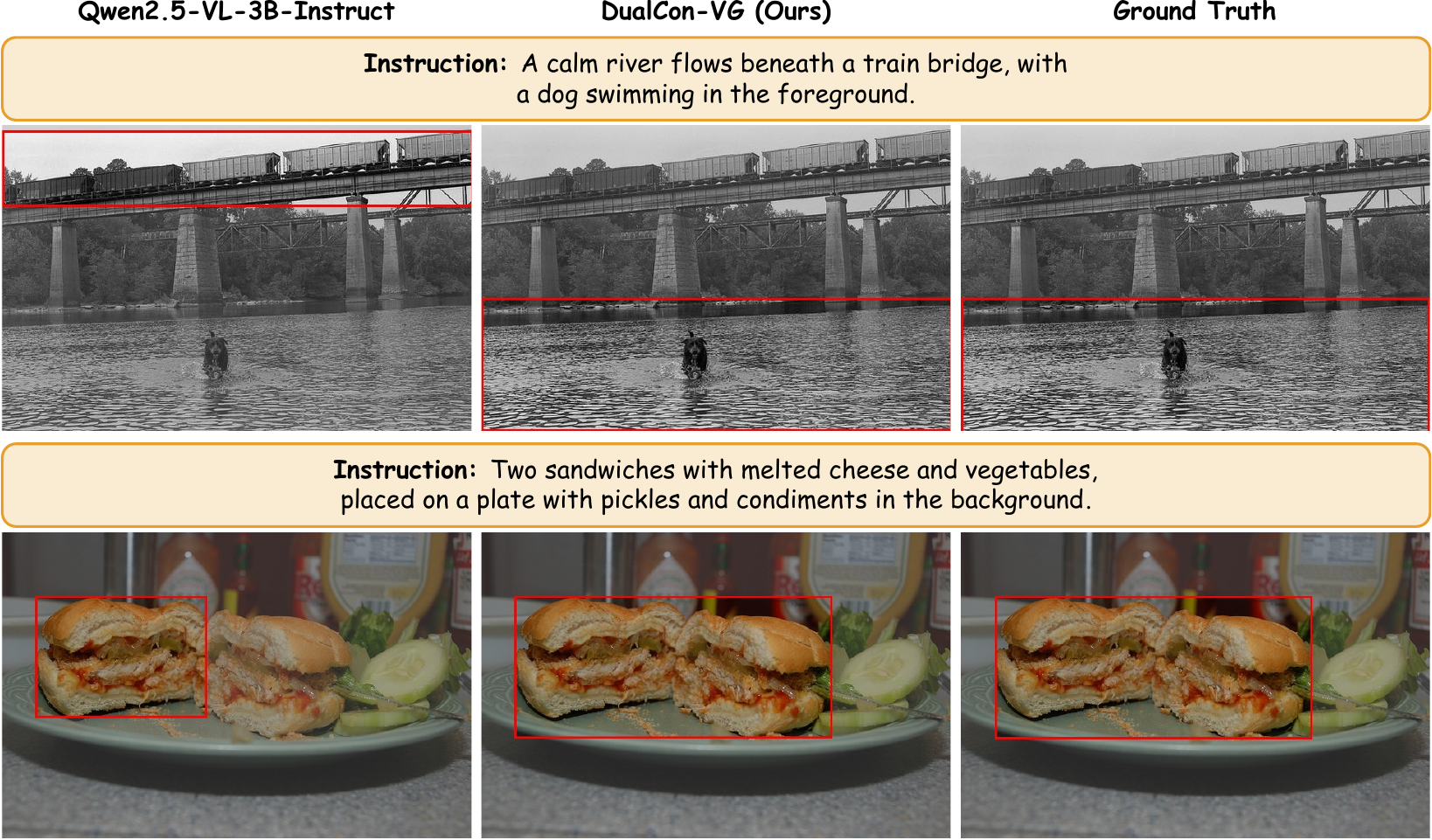}
    \caption{Qualitative comparison for general visual grounding on GroundingSuite. Across targets of varying granularities, DualCon-VG localizes regions that better align with the text instructions.}
    \label{fig:gvg}
\end{figure*}

\subsection{Computational Overhead}\label{sec:computational-overhead}
Compared with standard label-based GRPO, DualCon-VG incurs extra computation in the visual referring step, requiring teacher-forced forward passes over paired visual inputs across the sampled rollouts to compute the Semantic Consistency Score. It is therefore important to examine whether the performance gains of DualCon-VG come at the cost of substantial computational overhead. In principle, however, these additional forward passes are executed in parallel without autoregressive decoding, making them much faster than rollout generation and incurring only limited theoretical overhead. To empirically verify this analysis, we compare the training time per step and single-device peak memory usage of DualCon-VG with those of label-based GRPO under identical training settings. As shown in Table~\ref{tab:computational-overhead}, DualCon-VG increases the training time per step by only 4.20 seconds and single-device peak memory usage by 3.86 GiB. Overall, DualCon-VG improves visual grounding performance on unlabeled test samples with only a modest increase in computational cost during adaptation and introduces no extra overhead during inference.

\subsection{Ablation Studies}
\label{sec:ablation-study}

\subsubsection{Ablation Study on Dual Consistency Scores}\label{sec:ablation-scores}
We ablate the Spatial Consistency Score $s^{\mathrm{spa}}$ and the Semantic Consistency Score $s^{\mathrm{sem}}$ on the RefCOCOs validation splits for GVG, as well as on ScreenSpot-v2 and ScreenSpot-Pro for GUI grounding, to evaluate their individual contributions and complementarity. As shown in Table~\ref{tab:components}, using either score alone consistently outperforms the base model, confirming that both the visual grounding and visual referring perspectives provide effective signals for pseudo-label selection. While using $s^{\mathrm{spa}}$ alone already yields substantial performance gains by capturing spatial consensus across sampled rollouts, combining both scores via dual consistency in the full DualCon-VG achieves the best performance across all benchmarks, notably surpassing the spatial-only variant by 3.10\% on the challenging full-screen GUI benchmark ScreenSpot-Pro. These results confirm the complementarity of spatial and semantic consistency, demonstrating that semantic verification from the visual referring perspective effectively improves pseudo-label quality beyond spatial agreement alone.

\subsubsection{Ablation Study on the Quantile Parameter}
We perform an ablation study on the RefCOCOs validation splits to investigate the impact of the quantile parameter $\rho$ on DualCon-VG. As shown in Fig.~\ref{fig:ablation-rho}, DualCon-VG consistently improves over the base model across different values of $\rho$, demonstrating its robustness to this hyperparameter, while uniformly achieving peak accuracy at $\rho = 0.25$ across all three datasets. Setting $\rho = 0$ retains more unreliable token signals, whereas overly large values may down-weight informative tokens. We therefore adopt $\rho = 0.25$ as our default setting in the main experiments.

\subsubsection{Ablation Study on Perturbation Strategies}
Since visual perturbation directly underlies the Semantic Consistency Score, we evaluate different perturbation strategies on the \mbox{RefCOCOs} validation splits and GroundingSuite. Specifically, we compare our default mean padding against two alternative strategies, zero padding and Gaussian blur. As detailed in Section~\ref{sec:visual-perturbation}, mean padding replaces all pixels within the predicted box with their channel-wise mean values, whereas zero padding sets all pixel values inside the region to zero and Gaussian blur applies a Gaussian filter to smooth the enclosed pixels. As shown in Table~\ref{tab:perturbation}, all three strategies improve over the base model, while mean padding achieves the best overall performance across all benchmarks. This advantage likely stems from its ability to suppress discriminative visual evidence within the candidate region while better preserving natural image statistics. In contrast, zero padding introduces a high-contrast black patch that often lies out of distribution and may act as an unintended visual cue, whereas Gaussian blur may leave residual visual cues by insufficiently suppressing the region content. Based on these findings, we adopt mean padding as our default perturbation strategy.

\subsubsection{Ablation Study on Training Epochs}

We conduct an ablation study on the RefCOCOs validation splits to examine the effect of the number of TTRL training epochs. As shown in Table~\ref{tab:epochs}, performance consistently improves during the first three epochs across all three datasets, indicating that DualCon-VG can adapt effectively with only a few epochs of optimization. Beyond three epochs, performance largely saturates or slightly declines, with only marginal gains on RefCOCO and RefCOCO+ and a minor drop on RefCOCOg. We therefore use three training epochs in the main experiments to achieve a favorable trade-off between adaptation performance and training efficiency.

\subsection{Qualitative Results}\label{sec:qualitative-results}
\subsubsection{Qualitative Comparison on GUI Grounding}\label{sec:qualitative-on-guig}
For GUI grounding, we present a qualitative comparison of DualCon-VG against the Qwen2.5-VL-3B-Instruct~\citep{bai2025qwen25vltechnicalreport} baseline and GUI-RCPO~\citep{du2026test} on ScreenSpot-v2~\citep{wu2025osatlas}. As shown in Fig.~\ref{fig:gui-comparison}, DualCon-VG produces bounding boxes that more faithfully match the ground-truth regions in both location and extent, whereas GUI-RCPO tends to collapse onto overly compact regions. By selecting complete candidate boxes as pseudo-labels via dual consistency, DualCon-VG not only preserves the full target extent but also improves instruction-region alignment against visually or semantically misleading distractors. For example, in the second row of Fig.~\ref{fig:gui-comparison}, both Qwen2.5-VL-3B-Instruct and GUI-RCPO are misled into localizing the ``\texttt{Play}'' button, whereas DualCon-VG accurately localizes the ``\texttt{Spider}'' game tile specified by the instruction.

\subsubsection{Qualitative Comparison on General Visual Grounding}\label{sec:qualitative-on-visual-grounding}
For general visual grounding, we qualitatively compare DualCon-VG with Qwen2.5-VL-3B-Instruct~\citep{bai2025qwen25vltechnicalreport} on GroundingSuite~\citep{hu2025groundingsuite}. As illustrated in the first row of Fig.~\ref{fig:gvg}, DualCon-VG accurately identifies the ``\texttt{calm river}'' region despite the distracting ``\texttt{train bridge}''. In the second row, it also captures the numerical cue ``\texttt{Two}'' in the instruction more faithfully than the base model. Together, these examples demonstrate that DualCon-VG localizes target regions that better align with the text instructions.

\section{Conclusion}\label{sec:conclusion}
This work investigates test-time reinforcement learning (TTRL) for visual grounding, where continuous coordinate outputs make majority-vote-based pseudo-label selection impractical, while spatial consensus alone can reinforce semantically incorrect predictions. To address these challenges, we propose DualCon-VG, a dual-consistency TTRL framework that exploits the reciprocity between visual grounding and visual referring to select reliable pseudo-labels from unlabeled test data. Specifically, DualCon-VG combines a Spatial Consistency Score from the visual grounding perspective that measures each candidate's agreement with the overall spatial consensus in continuous coordinate space and a Semantic Consistency Score from the visual referring perspective that quantifies region-instruction alignment via visual information gain, mitigating pseudo-label noise from spatial agreement alone. Extensive experiments across general visual grounding and GUI grounding benchmarks demonstrate that DualCon-VG consistently improves grounding performance with only a small number of unlabeled samples and generalizes effectively across datasets, tasks, and model backbones. These findings highlight dual-consistency TTRL as a data-efficient paradigm for adapting vision-language models to downstream visual grounding tasks without annotations.

\textit{Limitations and Future Work.} Despite the strong performance of DualCon-VG, two limitations remain and motivate future work. First, DualCon-VG currently focuses on single-image grounding with bounding-box outputs, leaving broader grounding modalities and output formats unexplored. Future work can extend its spatial-semantic dual consistency to more complex settings, such as multi-image grounding, referring expression segmentation, and video grounding. Second, computing the Semantic Consistency Score relies on manually designed, task-specific visual referring prompts, which introduces additional engineering effort when adapting to new grounding scenarios. Automatically generating or optimizing these prompts offers a promising avenue to reduce manual effort and broaden the applicability of dual-consistency TTRL.

\backmatter
\section*{Declarations}

\bmhead{Competing Interests} The authors have no competing interests to disclose.

\bmhead{Data Availability} Our code and data will be made publicly available at \url{https://github.com/deng-ai-lab/DualCon-VG} to support full reproducibility of our method and experiments.


\bibliography{sn-bibliography}

@article{peng2023kosmos,
  title={Kosmos-2: Grounding multimodal large language models to the world},
  author={Peng, Zhiliang and Wang, Wenhui and Dong, Li and Hao, Yaru and Huang, Shaohan and Ma, Shuming and Wei, Furu},
  journal={arXiv preprint arXiv:2306.14824},
  year={2023}
}

@inproceedings{you2024ferret,
  title={Ferret: Refer and ground anything anywhere at any granularity},
  author={You, Haoxuan and Zhang, Haotian and Gan, Zhe and Du, Xianzhi and Zhang, Bowen and Wang, Zirui and Cao, Liangliang and Chang, Shih-Fu and Yang, Yinfei},
  booktitle={International Conference on Learning Representations},
  volume={2024},
  pages={57153--57180},
  year={2024}
}

@InProceedings{Li_2026_GroundingME,
    author    = {Li, Rang and Li, Lei and Ren, Shuhuai and Tian, Hao and Gu, Shuhao and Li, Shicheng and Yue, Zihao and Wang, Yudong and Ma, Wenhan and Yang, Zhe and Ma, Jingyuan and Sui, Zhifang and Luo, Fuli},
    title     = {GroundingME: Exposing the Visual Grounding Gap in MLLMs through Multi-Dimensional Evaluation},
    booktitle = {Proceedings of the IEEE/CVF Conference on Computer Vision and Pattern Recognition (CVPR)},
    month     = {June},
    year      = {2026},
    pages     = {2412-2422}
}

@inproceedings{huang2025roboground,
  title={Roboground: Robotic manipulation with grounded vision-language priors},
  author={Huang, Haifeng and Chen, Xinyi and Chen, Yilun and Li, Hao and Han, Xiaoshen and Wang, Zehan and Wang, Tai and Pang, Jiangmiao and Zhao, Zhou},
  booktitle={2025 IEEE/CVF Conference on Computer Vision and Pattern Recognition (CVPR)},
  pages={22540--22550},
  year={2025},
  organization={IEEE}
}

@inproceedings{li2025vip,
title={{VIP}: Vision Instructed Pre-training for Robotic Manipulation},
author={Zhuoling Li and LiangLiang Ren and Jinrong Yang and Yong Zhao and Xiaoyang Wu and Zhenhua Xu and Xiang Bai and Hengshuang Zhao},
booktitle={Forty-second International Conference on Machine Learning},
year={2025},
url={https://openreview.net/forum?id=ccUNMIbpcf}
}

@article{zheng2026pasg,
  title={PASG-RoboKeyBench: A Closed-Loop Automated Framework and Benchmark for Operation Primitive Extraction and Semantic Anchoring in Robotic Manipulation},
  author={Zheng, Yifan and Pan, Siyu and Zhu, Zhihao and Liu, Yibin and Ge, Yiheng and Zhang, Yuhao and Chen, Zanxin and Xu, Congsheng and Yang, Xiaokang and Jin, Yaohui and others},
  journal={International Journal of Computer Vision},
  volume={134},
  number={11},
  pages={488},
  year={2026},
  publisher={Springer}
}

@InProceedings{Zhang2026OmniDriveR1,
    author    = {Zhang, Zhenguo and Zheng, Haohan and Wang, Yishen and Xu, Le and Deng, Tianchen and Chen, Xuefeng and Chen, Qu and Zhang, Bo and Huang, Wuxiong},
    title     = {OmniDrive-R1: Reinforcement-driven Interleaved Multi-modal Chain-of-Thought for Trustworthy Vision-Language Autonomous Driving},
    booktitle = {Proceedings of the IEEE/CVF Conference on Computer Vision and Pattern Recognition (CVPR) Findings},
    month     = {June},
    year      = {2026},
    pages     = {1106-1116}
}

@InProceedings{Liao2026ThinkDeeper,
    author    = {Liao, Haicheng and Shen, Huanming and Wang, Bonan and Li, Yongkang and Tang, Yihong and Wang, Chengyue and Zhuang, Dingyi and Chen, Kehua and Yang, Hai and Xu, Chengzhong and Li, Zhenning},
    title     = {Think Before You Drive: World Model-Inspired Multimodal Grounding},
    booktitle = {Proceedings of the IEEE/CVF Conference on Computer Vision and Pattern Recognition (CVPR)},
    month     = {June},
    year      = {2026},
    pages     = {3677-3687}
}

@article{cao2025ground,
  title={Ground-r1: Incentivizing grounded visual reasoning via reinforcement learning},
  author={Cao, Meng and Zhao, Haoze and Zhang, Can and Chang, Xiaojun and Reid, Ian and Liang, Xiaodan},
  journal={arXiv preprint arXiv:2505.20272},
  year={2025}
}

@inproceedings{wang2026vgr,
  title={Vgr: Visual grounded reasoning},
  author={Wang, Jiacong and Kang, Zijian and Wang, Haochen and Liang, Xiao and Wang, Ya and Li, Jiawen and Wu, Bohong and Ran, Jiao and Jiang, Haiyong and Feng, Chao and others},
  booktitle={International Conference on Learning Representations},
  volume={2026},
  pages={89506--89528},
  year={2026}
}

@InProceedings{Wu2026GroundedCoT,
    author    = {Wu, Qiong and Yang, Xiangcong and Zhou, Yiyi and Fang, Chenxin and Song, Baiyang and Sun, Xiaoshuai and Ji, Rongrong},
    title     = {Grounded Chain-of-Thought for Multimodal Large Language Models},
    booktitle = {Proceedings of the IEEE/CVF Conference on Computer Vision and Pattern Recognition (CVPR)},
    month     = {June},
    year      = {2026},
    pages     = {33577-33587}
}

@article{luo2026dr,
  title={Dr. V: A Hierarchical Perception-Temporal-Cognition Framework to Diagnose Video Hallucination by Fine-Grained Spatial-Temporal Grounding},
  author={Luo, Meng and Wu, Shengqiong and Jing, Liqiang and Ju, Tianjie and Zheng, Li and Lai, Jinxiang and Wu, Tianlong and Du, Xinya and Li, Jian and Yan, Siyuan and others},
  journal={International Journal of Computer Vision},
  volume={134},
  number={6},
  pages={278},
  year={2026},
  publisher={Springer}
}

@article{chen2022understanding,
  title={Understanding synonymous referring expressions via contrastive features},
  author={Chen, Yi-Wen and Tsai, Yi-Hsuan and Yang, Ming-Hsuan},
  journal={International Journal of Computer Vision},
  volume={130},
  number={10},
  pages={2501--2516},
  year={2022},
  publisher={Springer}
}

@article{zhao2023bubogpt,
  title={Bubogpt: Enabling visual grounding in multi-modal llms},
  author={Zhao, Yang and Lin, Zhijie and Zhou, Daquan and Huang, Zilong and Feng, Jiashi and Kang, Bingyi},
  journal={arXiv preprint arXiv:2307.08581},
  year={2023}
}

@article{luo2024towards,
  title={Towards language-guided visual recognition via dynamic convolutions},
  author={Luo, Gen and Zhou, Yiyi and Sun, Xiaoshuai and Wu, Yongjian and Gao, Yue and Ji, Rongrong},
  journal={International Journal of Computer Vision},
  volume={132},
  number={1},
  pages={1--19},
  year={2024},
  publisher={Springer}
}

@inproceedings{liu2024grounding,
  title={Grounding dino: Marrying dino with grounded pre-training for open-set object detection},
  author={Liu, Shilong and Zeng, Zhaoyang and Ren, Tianhe and Li, Feng and Zhang, Hao and Yang, Jie and Jiang, Qing and Li, Chunyuan and Yang, Jianwei and Su, Hang and others},
  booktitle={European conference on computer vision},
  pages={38--55},
  year={2024},
  organization={Springer}
}

@inproceedings{zhang2024llava,
  title={Llava-grounding: Grounded visual chat with large multimodal models},
  author={Zhang, Hao and Li, Hongyang and Li, Feng and Ren, Tianhe and Zou, Xueyan and Liu, Shilong and Huang, Shijia and Gao, Jianfeng and Lei Zhang and Li, Chunyuan and others},
  booktitle={European Conference on Computer Vision},
  pages={19--35},
  year={2024},
  organization={Springer}
}

@inproceedings{li2024groundinggpt,
  title={Groundinggpt: Language enhanced multi-modal grounding model},
  author={Li, Zhaowei and Xu, Qi and Zhang, Dong and Song, Hang and Cai, Yiqing and Qi, Qi and Zhou, Ran and Pan, Junting and Li, Zefeng and Tu, Vu and others},
  booktitle={Proceedings of the 62nd Annual Meeting of the Association for Computational Linguistics (Volume 1: Long Papers)},
  pages={6657--6678},
  year={2024}
}

@inproceedings{lai2024lisa,
  title={Lisa: Reasoning segmentation via large language model},
  author={Lai, Xin and Tian, Zhuotao and Chen, Yukang and Li, Yanwei and Yuan, Yuhui and Liu, Shu and Jia, Jiaya},
  booktitle={2024 IEEE/CVF Conference on Computer Vision and Pattern Recognition (CVPR)},
  pages={9579--9589},
  year={2024},
  organization={IEEE}
}

@inproceedings{li2025migician,
  title={Migician: Revealing the magic of free-form multi-image grounding in multimodal large language models},
  author={Li, You and Huang, Heyu and Chen, Chi and Huang, Kaiyu and Huang, Chao and Guo, Zonghao and Liu, Zhiyuan and Xu, Jinan and Li, Yuhua and Li, Ruixuan and others},
  booktitle={Findings of the Association for Computational Linguistics: ACL 2025},
  pages={9845--9867},
  year={2025}
}

@inproceedings{sun2025visual,
  title={Visual intention grounding for egocentric assistants},
  author={Sun, Pengzhan and Xiao, Junbin and Tse, Tze Ho Elden and Li, Yicong and Akula, Arjun and Yao, Angela},
  booktitle={2025 IEEE/CVF International Conference on Computer Vision (ICCV)},
  pages={2512--2522},
  year={2025},
  organization={IEEE}
}

@article{zhu2026ioupd,
  title={IoUPD: IoU-Aware Privileged Distillation for Visual Grounding with Multimodal Large Language Models},
  author={Zhu, Xiuyuan and Lu, Ke and Wu, Hao and Du, Zijin and Zhang, Dongming and Xue, Jian},
  journal={arXiv preprint arXiv:2607.15732},
  year={2026}
}

@article{shen2025vlm,
  title={Vlm-r1: A stable and generalizable r1-style large vision-language model},
  author={Shen, Haozhan and Liu, Peng and Li, Jingcheng and Fang, Chunxin and Ma, Yibo and Liao, Jiajia and Shen, Qiaoli and Zhang, Zilun and Zhao, Kangjia and Zhang, Qianqian and others},
  journal={arXiv preprint arXiv:2504.07615},
  year={2025}
}

@inproceedings{liu2025visual,
  title={Visual-rft: Visual reinforcement fine-tuning},
  author={Liu, Ziyu and Sun, Zeyi and Zang, Yuhang and Dong, Xiaoyi and Cao, Yuhang and Duan, Haodong and Lin, Dahua and Wang, Jiaqi},
  booktitle={2025 IEEE/CVF International Conference on Computer Vision (ICCV)},
  pages={2034--2044},
  year={2025},
  organization={IEEE}
}

@article{bai2025univg,
  title={UniVG-R1: Reasoning Guided Universal Visual Grounding with Reinforcement Learning},
  author={Bai, Sule and Li, Mingxing and Liu, Yong and Tang, Jing and Zhang, Haoji and Sun, Lei and Chu, Xiangxiang and Tang, Yansong},
  journal={arXiv preprint arXiv:2505.14231},
  year={2025}
}

@inproceedings{liu2026visionreasoner,
  title={Visionreasoner: Unified reasoning-integrated visual perception via reinforcement learning},
  author={Liu, Yuqi and Qu, Tianyuan and Zhong, Zhisheng and Peng, Bohao and Liu, Shu and Yu, Bei and Jia, Jiaya},
  booktitle={International Conference on Learning Representations},
  volume={2026},
  pages={94069--94086},
  year={2026}
}

@inproceedings{huang2025samr,
title={{SAM}-R1: Leveraging {SAM} for Reward Feedback in Multimodal Segmentation via Reinforcement Learning},
author={Jiaqi Huang and Zunnan Xu and Jun Zhou and Ting Liu and Yicheng Xiao and Mingwen Ou and Bowen Ji and Xiu Li and Kehong Yuan},
booktitle={The Thirty-ninth Annual Conference on Neural Information Processing Systems},
year={2025},
url={https://openreview.net/forum?id=dHOSTp8MBl}
}

@inproceedings{zuo2025ttrl,
title={{TTRL}: Test-Time Reinforcement Learning},
author={Yuxin Zuo and Kaiyan Zhang and Li Sheng and Shang Qu and Ganqu Cui and Xuekai Zhu and Haozhan Li and Yuchen Zhang and Xinwei Long and Ermo Hua and Biqing Qi and Youbang Sun and Zhiyuan Ma and Lifan Yuan and Ning Ding and Bowen Zhou},
booktitle={The Thirty-ninth Annual Conference on Neural Information Processing Systems},
year={2025},
url={https://openreview.net/forum?id=VuVhgEiu20}
}

@inproceedings{singh2026ttrv,
  title={Ttrv: Test-time reinforcement learning for vision language models},
  author={Singh, Akshit and Marjit, Shyam and Lin, Wei and Gavrikov, Paul and Yeung-Levy, Serena and Kuehne, Hilde and Feris, Rog{\'e}rio and Doveh, Sivan and Glass, James and Mirza, M Jehanzeb},
  booktitle={Proceedings of the IEEE/CVF Conference on Computer Vision and Pattern Recognition},
  pages={33153--33163},
  year={2026}
}

@inproceedings{he2026far,
  title={How Far Can Unsupervised RLVR Scale LLM Training?},
  author={He, Bingxiang and Zuo, Yuxin and Liu, Zeyuan and Zhao, Shangziqi and Fu, Zixuan and Yang, Junlin and Qian, Cheng and Zhang, Kaiyan and Fan, Yuchen and Cui, Ganqu and others},
  booktitle={International Conference on Learning Representations},
  volume={2026},
  pages={14823--14865},
  year={2026}
}

@inproceedings{yu2026restrain,
title={{RESTRAIN}: From Spurious Votes to Signals {\textemdash} Self-Training {RL} with Self-Penalization},
author={Zhaoning Yu and Zhaolun Su and Leitian Tao and Haozhu Wang and Aashu Singh and Hanchao Yu and Jianyu Wang and Hongyang Gao and Weizhe Yuan and Jason E Weston and Ping Yu and Jing Xu},
booktitle={The Fourteenth International Conference on Learning Representations},
year={2026},
url={https://openreview.net/forum?id=87ySF7viys}
}

@article{lin2026detecting,
  title={Detecting and Mitigating the Correct-Answer Extinction Window in Test-Time Reinforcement Learning with Majority Voting},
  author={Lin, Hongxiang and Kuai, Zhirui and Xue, Erpeng and Wang, Lei},
  journal={arXiv preprint arXiv:2605.19444},
  year={2026}
}

@inproceedings{du2026test,
  title={Test-time reinforcement learning for gui grounding via region consistency},
  author={Du, Yong and Yan, Yuchen and Tang, Fei and Lu, Zhengxi and Zong, Chang and Lu, Weiming and Jiang, Shengpei and Shen, Yongliang},
  booktitle={Proceedings of the AAAI Conference on Artificial Intelligence},
  volume={40},
  number={36},
  pages={30593--30601},
  year={2026}
}

@article{shannon1948mathematical,
  title={A mathematical theory of communication},
  author={Shannon, Claude Elwood},
  journal={The Bell system technical journal},
  volume={27},
  number={3},
  pages={379--423},
  year={1948},
  publisher={Nokia Bell Labs}
}

@article{shao2024deepseekmath,
  title={Deepseekmath: Pushing the limits of mathematical reasoning in open language models},
  author={Shao, Zhihong and Wang, Peiyi and Zhu, Qihao and Xu, Runxin and Song, Junxiao and Bi, Xiao and Zhang, Haowei and Zhang, Mingchuan and Li, YK and Wu, Yang and others},
  journal={arXiv preprint arXiv:2402.03300},
  year={2024}
}

@inproceedings{mao2016generation,
  title={Generation and comprehension of unambiguous object descriptions},
  author={Mao, Junhua and Huang, Jonathan and Toshev, Alexander and Camburu, Oana and Yuille, Alan L and Murphy, Kevin},
  booktitle={Proceedings of the IEEE conference on computer vision and pattern recognition},
  pages={11--20},
  year={2016}
}

@inproceedings{yu2016modeling,
  title={Modeling context in referring expressions},
  author={Yu, Licheng and Poirson, Patrick and Yang, Shan and Berg, Alexander C and Berg, Tamara L},
  booktitle={Computer Vision--ECCV 2016: 14th European Conference, Amsterdam, The Netherlands, October 11-14, 2016, Proceedings, Part II 14},
  pages={69--85},
  year={2016},
  organization={Springer}
}

@inproceedings{hu2025groundingsuite,
  title={Groundingsuite: Measuring complex multi-granular pixel grounding},
  author={Hu, Rui and Zhu, Lianghui and Zhang, Yuxuan and Cheng, Tianheng and Liu, Lei and Liu, Heng and Ran, Longjin and Chen, Xiaoxin and Liu, Wenyu and Wang, Xinggang},
  booktitle={2025 IEEE/CVF International Conference on Computer Vision (ICCV)},
  pages={23105--23114},
  year={2025},
  organization={IEEE}
}

@inproceedings{cheng2024seeclick,
  title={Seeclick: Harnessing gui grounding for advanced visual gui agents},
  author={Cheng, Kanzhi and Sun, Qiushi and Chu, Yougang and Xu, Fangzhi and Li, YanTao and Zhang, Jianbing and Wu, Zhiyong},
  booktitle={Proceedings of the 62nd Annual Meeting of the Association for Computational Linguistics (Volume 1: Long Papers)},
  pages={9313--9332},
  year={2024}
}

@inproceedings{wu2025osatlas,
title={{OS}-{ATLAS}: Foundation Action Model for Generalist {GUI} Agents},
author={Zhiyong Wu and Zhenyu Wu and Fangzhi Xu and Yian Wang and Qiushi Sun and Chengyou Jia and Kanzhi Cheng and Zichen Ding and Liheng Chen and Paul Pu Liang and Yu Qiao},
booktitle={The Thirteenth International Conference on Learning Representations},
year={2025},
url={https://openreview.net/forum?id=n9PDaFNi8t}
}

@inproceedings{li2025screenspot,
  title={Screenspot-pro: Gui grounding for professional high-resolution computer use},
  author={Li, Kaixin and Meng, Ziyang and Lin, Hongzhan and Luo, Ziyang and Tian, Yuchen and Ma, Jing and Huang, Zhiyong and Chua, Tat-Seng},
  booktitle={Proceedings of the 33rd ACM International Conference on Multimedia},
  pages={8778--8786},
  year={2025}
}

@inproceedings{subramanian2022reclip,
  title={Reclip: A strong zero-shot baseline for referring expression comprehension},
  author={Subramanian, Sanjay and Merrill, William and Darrell, Trevor and Gardner, Matt and Singh, Sameer and Rohrbach, Anna},
  booktitle={Proceedings of the 60th Annual Meeting of the Association for Computational Linguistics (Volume 1: Long Papers)},
  pages={5198--5215},
  year={2022}
}

@inproceedings{li2022grounded,
  title={Grounded language-image pre-training},
  author={Li, Liunian Harold and Zhang, Pengchuan and Zhang, Haotian and Yang, Jianwei and Li, Chunyuan and Zhong, Yiwu and Wang, Lijuan and Yuan, Lu and Zhang, Lei and Hwang, Jenq-Neng and others},
  booktitle={2022 IEEE/CVF Conference on Computer Vision and Pattern Recognition (CVPR)},
  pages={10955--10965},
  year={2022},
  organization={IEEE}
}

@inproceedings{jin2023refclip,
  author={Jin, Lei and Luo, Gen and Zhou, Yiyi and Sun, Xiaoshuai and Jiang, Guannan and Shu, Annan and Ji, Rongrong},
  booktitle={2023 IEEE/CVF Conference on Computer Vision and Pattern Recognition (CVPR)}, 
  title={RefCLIP: A Universal Teacher for Weakly Supervised Referring Expression Comprehension}, 
  year={2023},
  volume={},
  number={},
  pages={01-10},
  doi={10.1109/CVPR52729.2023.00263}}

@inproceedings{cheng2024yolo,
  title={Yolo-world: Real-time open-vocabulary object detection},
  author={Cheng, Tianheng and Song, Lin and Ge, Yixiao and Liu, Wenyu and Wang, Xinggang and Shan, Ying},
  booktitle={2024 IEEE/CVF Conference on Computer Vision and Pattern Recognition (CVPR)},
  pages={16901--16911},
  year={2024},
  organization={IEEE}
}

@inproceedings{radford2021learning,
  title={Learning transferable visual models from natural language supervision},
  author={Radford, Alec and Kim, Jong Wook and Hallacy, Chris and Ramesh, Aditya and Goh, Gabriel and Agarwal, Sandhini and Sastry, Girish and Askell, Amanda and Mishkin, Pamela and Clark, Jack and others},
  booktitle={International conference on machine learning},
  pages={8748--8763},
  year={2021},
  organization={PMLR}
}

@article{liu2025seg,
  title={Seg-zero: Reasoning-chain guided segmentation via cognitive reinforcement},
  author={Liu, Yuqi and Peng, Bohao and Zhong, Zhisheng and Yue, Zihao and Lu, Fanbin and Yu, Bei and Jia, Jiaya},
  journal={arXiv preprint arXiv:2503.06520},
  year={2025}
}

@article{wang2025pixelthink,
  title={Pixelthink: Towards efficient chain-of-pixel reasoning},
  author={Wang, Song and Fang, Gongfan and Kong, Lingdong and Li, Xiangtai and Xu, Jianyun and Yang, Sheng and Li, Qiang and Zhu, Jianke and Wang, Xinchao},
  journal={arXiv preprint arXiv:2505.23727},
  year={2025}
}

@inproceedings{yu2025perceptionr,
title={Perception-R1: Pioneering Perception Policy with Reinforcement Learning},
author={En Yu and Kangheng Lin and Liang Zhao and jisheng yin and Yana Wei and Yuang Peng and Haoran Wei and Jianjian Sun and Chunrui Han and Zheng Ge and Xiangyu Zhang and Daxin Jiang and Jingyu Wang and Wenbing Tao},
booktitle={The Thirty-ninth Annual Conference on Neural Information Processing Systems},
year={2025},
url={https://openreview.net/forum?id=BeXcXrXetA}
}

@inproceedings{tang2026gui,
  title={GUI-G$^2$: Gaussian Reward Modeling for GUI Grounding},
  author={Tang, Fei and Gu, Zhangxuan and Lu, Zhengxi and Liu, Xuyang and Shen, Shuheng and Meng, Changhua and Wang, Wen and Zhang, Wenqi and Shen, Yongliang and Lu, Weiming and others},
  booktitle={Proceedings of the AAAI Conference on Artificial Intelligence},
  volume={40},
  number={39},
  pages={33214--33222},
  year={2026}
}

@inproceedings{xu2021softteacher,
  author={Xu, Mengde and Zhang, Zheng and Hu, Han and Wang, Jianfeng and Wang, Lijuan and Wei, Fangyun and Bai, Xiang and Liu, Zicheng},
  booktitle={2021 IEEE/CVF International Conference on Computer Vision (ICCV)}, 
  title={End-to-End Semi-Supervised Object Detection with Soft Teacher}, 
  year={2021},
  volume={},
  number={},
  pages={3040-3049},
  doi={10.1109/ICCV48922.2021.00305}}

@inproceedings{liu2021unbiased,
title={Unbiased Teacher for Semi-Supervised Object Detection},
author={Yen-Cheng Liu and Chih-Yao Ma and Zijian He and Chia-Wen Kuo and Kan Chen and Peizhao Zhang and Bichen Wu and Zsolt Kira and Peter Vajda},
booktitle={International Conference on Learning Representations},
year={2021},
url={https://openreview.net/forum?id=MJIve1zgR\_}
}

@inproceedings{li2022pseudoco,
author="Li, Gang
and Li, Xiang
and Wang, Yujie
and Wu, Yichao
and Liang, Ding
and Zhang, Shanshan",
editor="Avidan, Shai
and Brostow, Gabriel
and Ciss{\'e}, Moustapha
and Farinella, Giovanni Maria
and Hassner, Tal",
title="PseCo: Pseudo Labeling and Consistency Training for Semi-Supervised Object Detection",
booktitle="Computer Vision -- ECCV 2022",
year="2022",
publisher="Springer Nature Switzerland",
address="Cham",
pages="457--472",
isbn="978-3-031-20077-9"
}

@inproceedings{wang2023consistentteacher,
author={Wang, Xinjiang and Yang, Xingyi and Zhang, Shilong and Li, Yijiang and Feng, Litong and Fang, Shijie and Lyu, Chengqi and Chen, Kai and Zhang, Wayne},
booktitle={2023 IEEE/CVF Conference on Computer Vision and Pattern Recognition (CVPR)}, 
title={Consistent-Teacher: Towards Reducing Inconsistent Pseudo-Targets in Semi-Supervised Object Detection}, 
year={2023},
volume={},
number={},
pages={3240-3249},
doi={10.1109/CVPR52729.2023.00316}}

@inproceedings{jiang2022pseudoq,
  author={Jiang, Haojun and Lin, Yuanze and Han, Dongchen and Song, Shiji and Huang, Gao},
  booktitle={2022 IEEE/CVF Conference on Computer Vision and Pattern Recognition (CVPR)}, 
  title={Pseudo-Q: Generating Pseudo Language Queries for Visual Grounding}, 
  year={2022},
  volume={},
  number={},
  pages={15492-15502},
  doi={10.1109/CVPR52688.2022.01507}}

@inproceedings{wang2024omniq,
  author={Wang, Sai and Lin, Yutian and Wu, Yu},
  booktitle={2024 IEEE/CVF Conference on Computer Vision and Pattern Recognition (CVPR)}, 
  title={Omni-Q: Omni-Directional Scene Understanding for Unsupervised Visual Grounding}, 
  year={2024},
  volume={},
  number={},
  pages={14261-14270},
  doi={10.1109/CVPR52733.2024.01352}}

@inproceedings{yeh2018unsupervised,
  author={Yeh, Raymond A. and Do, Minh N. and Schwing, Alexander G.},
  booktitle={2018 IEEE/CVF Conference on Computer Vision and Pattern Recognition}, 
  title={Unsupervised Textual Grounding: Linking Words to Image Concepts}, 
  year={2018},
  volume={},
  number={},
  pages={6125-6134},
  doi={10.1109/CVPR.2018.00641}}

@inproceedings{sun2023refteacher,
  author={Sun, Jiamu and Luo, Gen and Zhou, Yiyi and Sun, Xiaoshuai and Jiang, Guannan and Wang, Zhiyu and Ji, Rongrong},
  booktitle={2023 IEEE/CVF Conference on Computer Vision and Pattern Recognition (CVPR)}, 
  title={RefTeacher: A Strong Baseline for Semi-Supervised Referring Expression Comprehension}, 
  year={2023},
  volume={},
  number={},
  pages={19144-19154},
  doi={10.1109/CVPR52729.2023.01835}}

@inproceedings{liu2023confidenceaware,
  author={Liu, Yang and Zhang, Jiahua and Chen, Qingchao and Peng, Yuxin},
  booktitle={2023 IEEE/CVF International Conference on Computer Vision (ICCV)}, 
  title={Confidence-aware Pseudo-label Learning for Weakly Supervised Visual Grounding}, 
  year={2023},
  volume={},
  number={},
  pages={2816-2826},
  doi={10.1109/ICCV51070.2023.00265}}

@inproceedings{he2024improved,
  author={He, Ruozhen and Cascante-Bonilla, Paola and Yang, Ziyan and Berg, Alexander C. and Ordonez, Vicente},
  booktitle={2024 IEEE/CVF Conference on Computer Vision and Pattern Recognition (CVPR)}, 
  title={Improved Visual Grounding through Self-Consistent Explanations}, 
  year={2024},
  volume={},
  number={},
  pages={13095-13105},
  doi={10.1109/CVPR52733.2024.01244}}

@inproceedings{xu2026structured,
author="Xu, Lian
and Bennamoun, Mohammed
and Boussaid, Farid
and Laga, Hamid
and Guo, Yulan
and Xu, Dan",
editor="Favaro, Paolo
and Kukelova, Zuzana
and Maki, Atsuto
and Rohrbach, Anna
and Schindler, Konrad
and Tombari, Federico",
title="Learning Structured Visual Compositional Representations for Weakly Supervised Referring Expression Comprehension",
booktitle="Computer Vision -- ECCV 2026",
year="2026",
publisher="Springer Nature Switzerland",
address="Cham",
pages="674--691",
isbn="978-3-032-37044-0"
}

@article{wang2020tent,
  title={Tent: Fully test-time adaptation by entropy minimization},
  author={Wang, Dequan and Shelhamer, Evan and Liu, Shaoteng and Olshausen, Bruno and Darrell, Trevor},
  journal={arXiv preprint arXiv:2006.10726},
  year={2020}
}

@article{fan2025robust,
  title={Robust Object Detection with Domain-Invariant Training and Continual Test-Time Adaptation.},
  author={Fan, Qi and Segu, Mattia and Schiele, Bernt and Dai, Dengxin and Tai, Yu-Wing and Tang, Chi-Keung},
  journal={International Journal of Computer Vision},
  volume={133},
  number={10},
  pages={6768--6793},
  year={2025},
  publisher={Springer}
}

@inproceedings{huang2026prototypebased,
title={Prototype-Based Test-Time Adaptation of Vision-Language Models},
author={Zhaohong Huang and Yuxin Zhang and Wenjing Liu and Fei Chao and Rongrong Ji},
booktitle={Forty-third International Conference on Machine Learning},
year={2026},
url={https://openreview.net/forum?id=ejmfnVdW2X}
}

@article{liu2024mlfa,
  title={MLFA: Toward realistic test time adaptive object detection by multi-level feature alignment},
  author={Liu, Yabo and Wang, Jinghua and Huang, Chao and Wu, Yiling and Xu, Yong and Cao, Xiaochun},
  journal={IEEE Transactions on Image Processing},
  volume={33},
  pages={5837--5848},
  year={2024},
  publisher={IEEE}
}

@inproceedings{chen2025mos,
  title={Mos: Model synergy for test-time adaptation on lidar-based 3d object detection},
  author={Chen, Zhuoxiao and Meng, Junjie and Baktashmotlagh, Mahsa and Zhang, Yonggang and Huang, Zi and Luo, Yadan},
  booktitle={International Conference on Learning Representations},
  volume={2025},
  pages={92784--92808},
  year={2025}
}

@article{yang2026grounding,
  title={Grounding-TTA: Test-Time Adaptation for Visual Grounding with Adaptive Bi-Contextual Self-Consistency Learning},
  author={Yang, Xianbin and Xu, Yifan and Xiao, Linhui and Huang, Jianhao and Yang, Xiaoshan and Xu, Changsheng},
  journal={arXiv preprint arXiv:2612.20839},
  year={2026}
}

@inproceedings{liu2026fly,
  title={On-the-fly vla adaptation via test-time reinforcement learning},
  author={Liu, Changyu and Liu, Yiyang and Wang, Taowen and Zhuang, Qiao and Liang, James Chenhao and Yang, Wenhao and Xu, Renjing and Wang, Qifan and Liu, Dongfang and Han, Cheng},
  booktitle={Proceedings of the 64th Annual Meeting of the Association for Computational Linguistics (Volume 1: Long Papers)},
  pages={40107--40125},
  year={2026}
}

@misc{wang2026ttpo,
  title   = {TTPO: Test-Time Policy Optimization},
  author  = {Wang, Aozhe and Lu, Zhengxi and Wang, Jianze and Lv, Shangke and
             Liu, Ying and Lu, Weiming and Xiao, Jun and Zhuang, Yueting and
             Yang, Hua and Chen, Qianglong and Shen, Yongliang},
  year    = {2026},
  eprint  = {2608.27448},
  archivePrefix = {arXiv},
  primaryClass  = {cs.CL},
  url     = {https://arxiv.org/abs/2608.27448}
}

@article{zhao2026self,
  title={Self-distilled reasoner: On-policy self-distillation for large language models},
  author={Zhao, Siyan and Xie, Zhihui and Liu, Mengchen and Huang, Jing and Pang, Guan and Chen, Feiyu and Grover, Aditya},
  journal={arXiv preprint arXiv:2601.18734},
  year={2026}
}

@inproceedings{liu2026learning,
  title={Learning from Reliable Negatives: Confidence-Anchored Test-Time Adaptation for GUI Grounding},
  author={Liu, Yizhou and Tang, Fei and Yan, Yuchen and Lu, Zhengxi and Nong, Songqin and Jiang, Tao and Xu, Wenhao and Zhang, Wenqi and Lu, Weiming and Xiao, Jun and others},
  booktitle={European Conference on Computer Vision},
  pages={227--244},
  year={2026},
  organization={Springer}
}

@inproceedings{wang2026perception,
  title={Perception-aware policy optimization for multimodal reasoning},
  author={Wang, Zhenhailong and Guo, Xuehang and Stoica, Sofia and Xu, Haiyang and Wang, Hongru and Ha, Hyeonjeong and Chen, Xiusi and Chen, Yangyi and Yan, Ming and Huang, Fei and others},
  booktitle={International Conference on Learning Representations},
  volume={2026},
  pages={80502--80530},
  year={2026}
}

@misc{bai2025qwen25vltechnicalreport,
  title={Qwen2.5-VL Technical Report}, 
  author={Shuai Bai and Keqin Chen and Xuejing Liu and Jialin Wang and Wenbin Ge and Sibo Song and Kai Dang and Peng Wang and Shijie Wang and Jun Tang and Humen Zhong and Yuanzhi Zhu and Mingkun Yang and Zhaohai Li and Jianqiang Wan and Pengfei Wang and Wei Ding and Zheren Fu and Yiheng Xu and Jiabo Ye and Xi Zhang and Tianbao Xie and Zesen Cheng and Hang Zhang and Zhibo Yang and Haiyang Xu and Junyang Lin},
  year={2025},
  eprint={2502.13923},
  archivePrefix={arXiv},
  primaryClass={cs.CV},
  url={https://arxiv.org/abs/2502.13923}, 
}

@inproceedings{rasley2020deepspeed,
  title={Deepspeed: System optimizations enable training deep learning models with over 100 billion parameters},
  author={Rasley, Jeff and Rajbhandari, Samyam and Ruwase, Olatunji and He, Yuxiong},
  booktitle={Proceedings of the 26th ACM SIGKDD international conference on knowledge discovery \& data mining},
  pages={3505--3506},
  year={2020}
}

@inproceedings{du2022visual,
  title={Visual grounding with transformers},
  author={Du, Ye and Fu, Zehua and Liu, Qingjie and Wang, Yunhong},
  booktitle={2022 IEEE International Conference on Multimedia and Expo (ICME)},
  pages={1--6},
  year={2022},
  organization={IEEE}
}

@inproceedings{deng2021transvg,
  title={Transvg: End-to-end visual grounding with transformers},
  author={Deng, Jiajun and Yang, Zhengyuan and Chen, Tianlang and Zhou, Wengang and Li, Houqiang},
  booktitle={Proceedings of the IEEE/CVF international conference on computer vision},
  pages={1769--1779},
  year={2021}
}

@article{li2021referring,
  title={Referring transformer: A one-step approach to multi-task visual grounding},
  author={Li, Muchen and Sigal, Leonid},
  journal={Advances in neural information processing systems},
  volume={34},
  pages={19652--19664},
  year={2021}
}

@inproceedings{kamath2021mdetr,
  title={Mdetr-modulated detection for end-to-end multi-modal understanding},
  author={Kamath, Aishwarya and Singh, Mannat and LeCun, Yann and Synnaeve, Gabriel and Misra, Ishan and Carion, Nicolas},
  booktitle={Proceedings of the IEEE/CVF international conference on computer vision},
  pages={1780--1790},
  year={2021}
}

@inproceedings{liu2023dq,
  title={Dq-detr: Dual query detection transformer for phrase extraction and grounding},
  author={Liu, Shilong and Huang, Shijia and Li, Feng and Zhang, Hao and Liang, Yaoyuan and Su, Hang and Zhu, Jun and Zhang, Lei},
  booktitle={Proceedings of the AAAI Conference on Artificial Intelligence},
  volume={37},
  number={2},
  pages={1728--1736},
  year={2023}
}

@article{chen2023shikra,
  title={Shikra: Unleashing multimodal llm's referential dialogue magic},
  author={Chen, Keqin and Zhang, Zhao and Zeng, Weili and Zhang, Richong and Zhu, Feng and Zhao, Rui},
  journal={arXiv preprint arXiv:2306.15195},
  year={2023}
}

@article{chen2024far,
  title={How far are we to gpt-4v? closing the gap to commercial multimodal models with open-source suites},
  author={Chen, Zhe and Wang, Weiyun and Tian, Hao and Ye, Shenglong and Gao, Zhangwei and Cui, Erfei and Tong, Wenwen and Hu, Kongzhi and Luo, Jiapeng and Ma, Zheng and others},
  journal={Science China Information Sciences},
  volume={67},
  number={12},
  pages={220101},
  year={2024},
  publisher={Springer}
}

@article{team2024gemini,
  title={Gemini 1.5: Unlocking multimodal understanding across millions of tokens of context},
  author={Team, Gemini and Georgiev, Petko and Lei, Ving Ian and Burnell, Ryan and Bai, Libin and Gulati, Anmol and Tanzer, Garrett and Vincent, Damien and Pan, Zhufeng and Wang, Shibo and others},
  journal={arXiv preprint arXiv:2403.05530},
  year={2024}
}

@article{hurst2024gpt,
  title={Gpt-4o system card},
  author={Hurst, Aaron and Lerer, Adam and Goucher, Adam P and Perelman, Adam and Ramesh, Aditya and Clark, Aidan and Ostrow, AJ and Welihinda, Akila and Hayes, Alan and Radford, Alec and others},
  journal={arXiv preprint arXiv:2410.21276},
  year={2024}
}

@article{zhu2025internvl3,
  title={Internvl3: Exploring advanced training and test-time recipes for open-source multimodal models},
  author={Zhu, Jinguo and Wang, Weiyun and Chen, Zhe and Liu, Zhaoyang and Ye, Shenglong and Gu, Lixin and Tian, Hao and Duan, Yuchen and Su, Weijie and Shao, Jie and others},
  journal={arXiv preprint arXiv:2504.10479},
  year={2025}
}

@article{wu2024deepseek,
  title={Deepseek-vl2: Mixture-of-experts vision-language models for advanced multimodal understanding},
  author={Wu, Zhiyu and Chen, Xiaokang and Pan, Zizheng and Liu, Xingchao and Liu, Wen and Dai, Damai and Gao, Huazuo and Ma, Yiyang and Wu, Chengyue and Wang, Bingxuan and others},
  journal={arXiv preprint arXiv:2412.10302},
  year={2024}
}

@inproceedings{zhou2025guig,
title={{GUI}-G1: Understanding R1-Zero-Like Training for Visual Grounding in {GUI} Agents},
author={Yuqi Zhou and Sunhao Dai and Shuai Wang and Kaiwen Zhou and Qinglin Jia and Jun Xu},
booktitle={The Thirty-ninth Annual Conference on Neural Information Processing Systems},
year={2025},
url={https://openreview.net/forum?id=1XLjrmKZ4p}
}

@article{bai2025qwen3,
  title={Qwen3-vl technical report},
  author={Bai, Shuai and Cai, Yuxuan and Chen, Ruizhe and Chen, Keqin and Chen, Xionghui and Cheng, Zesen and Deng, Lianghao and Ding, Wei and Gao, Chang and Ge, Chunjiang and others},
  journal={arXiv preprint arXiv:2511.21631},
  year={2025}
}

@inproceedings{liu2025mmbench,
author="Liu, Yuan
and Duan, Haodong
and Zhang, Yuanhan
and Li, Bo
and Zhang, Songyang
and Zhao, Wangbo
and Yuan, Yike
and Wang, Jiaqi
and He, Conghui
and Liu, Ziwei
and Chen, Kai
and Lin, Dahua",
editor="Leonardis, Ale{\v{s}}
and Ricci, Elisa
and Roth, Stefan
and Russakovsky, Olga
and Sattler, Torsten
and Varol, G{\"u}l",
title="MMBench: Is Your Multi-modal Model an All-Around Player?",
booktitle="Computer Vision -- ECCV 2024",
year="2025",
publisher="Springer Nature Switzerland",
address="Cham",
pages="216--233",
isbn="978-3-031-72658-3"
}

@misc{xai2024realworldqa,
  title={RealWorldQA},
  author={xAI},
  year={2024},
  publisher={Hugging Face},
  howpublished={https://huggingface.co/datasets/xai-org/RealWorldQA}
}

@article{chen2024we,
  title={Are we on the right way for evaluating large vision-language models?},
  author={Chen, Lin and Li, Jinsong and Dong, Xiaoyi and Zhang, Pan and Zang, Yuhang and Chen, Zehui and Duan, Haodong and Wang, Jiaqi and Qiao, Yu and Lin, Dahua and others},
  journal={Advances in Neural Information Processing Systems},
  volume={37},
  pages={27056--27087},
  year={2024}
}

@inproceedings{duan2024vlmevalkit,
  title={Vlmevalkit: An open-source toolkit for evaluating large multi-modality models},
  author={Duan, Haodong and Yang, Junming and Qiao, Yuxuan and Fang, Xinyu and Chen, Lin and Liu, Yuan and Dong, Xiaoyi and Zang, Yuhang and Zhang, Pan and Wang, Jiaqi and others},
  booktitle={Proceedings of the 32nd ACM International Conference on Multimedia},
  pages={11198--11201},
  year={2024}
}

\end{document}